%% file: acl_latex.tex
\documentclass[11pt]{article}
\usepackage[preprint]{acl}
\usepackage{times}
\usepackage{latexsym}
\usepackage[T1]{fontenc}
\usepackage[utf8]{inputenc}
\usepackage{microtype}
\usepackage{inconsolata}
\usepackage{graphicx}
\usepackage{amsmath,amssymb}
\usepackage{upgreek}
\usepackage{booktabs}
\usepackage{multirow}
\usepackage{colortbl}
\usepackage{xcolor}

\newcommand{\method}{\textsc{WorldOPD}}

\DeclareRobustCommand{\methodicon}[1]{\raisebox{-.09em}{\includegraphics[width=.87em]{figures/method_icons/#1.pdf}}}
\newcommand{\replayicon}{\methodicon{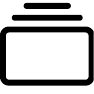}}
\newcommand{\envicon}{\methodicon{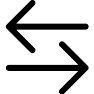}}
\newcommand{\worldicon}{\methodicon{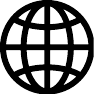}}

\newlength{\resultsmethodwidth}
\newlength{\resultsscorewidth}
\newcommand{\resultanchor}[2][\resultsscorewidth]{%
  \makebox[#1][c]{\hspace*{6pt}#2\hspace*{-6pt}}%
}
\newcommand{\resultbase}[1]{%
  \resultanchor{\makebox[0pt][r]{#1\hspace{0.3em}}}%
}
\def\resultdeltaparts#1#2\relax{%
  \makebox[0pt][c]{$#1$}\makebox[0pt][l]{\hspace{0.5em}#2}%
}
\newcommand{\resultscore}[2]{%
  \resultanchor{%
    \makebox[0pt][r]{#1\hspace{0.3em}}%
    \textsuperscript{\begingroup
      \ifdim#2pt<0pt\color[rgb]{0.72,0.18,0.18}\else\color[rgb]{0.16,0.48,0.28}\fi
      \fontsize{6}{6}\selectfont\resultdeltaparts#2\relax
    \endgroup}%
  }%
}

\title{WorldOPD: On-Policy Distillation for Agents in Teacher-Simulated Worlds}
\author{\mdseries{}Cehao Yang$^{1}$\thanks{Work done during internship at LIGHTSPEED.} \quad Rui Zhao$^{3}$ \quad Ziyi He$^{4}$ \quad
Xiaojun Wu$^{1}$ \\ Jing Yi$^{2}$\thanks{Corresponding author. \texttt{yijing-v@whu.edu.cn}} \quad Jian Guo$^{5}$ \quad Hui Xiong$^{1}$ \\
$^{1}$HKUST (GZ) \quad $^{2}$LIGHTSPEED \quad $^{3}$XMU \quad $^{4}$HKU \quad $^{5}$IDEA}

\begin{document}
\maketitle

\input{latex/0_abstract}
\input{latex/1_intro}
\input{latex/agent_opd}
\input{latex/3_worldopd}
\input{latex/4_mid_distillation}
\input{latex/5_multidomain}
\input{latex/2_related}
\input{latex/6_conclusion}

\bibliography{custom}

\clearpage
\appendix
\input{latex/appendix}

\end{document}

%% file: latex/0_abstract.tex
\begin{abstract}
In on-policy distillation (OPD), a student agent learns from a teacher's token-level feedback on its own actions. The student's next decision, however, depends on how the environment responds. A recorded trajectory cannot supply that response when the student takes a different action, and building an environment for every domain is costly. \emph{Can the same teacher generate the world in which the agent learns?}
We introduce \mbox{\method{}}, which lets agents learn in teacher-simulated worlds without recorded trajectories or access to target environments. The teacher generates worlds and tasks and simulates the consequences of student actions. As the world's designer, the teacher draws on privileged information to guide the student's decisions.
Training in these worlds outperforms replay on public datasets with fewer supervised tokens per epoch and yields better cross-environment generalization than OPD in a single real environment.
As a \emph{mid-distillation} paradigm, \mbox{\method{}} provides a shared initialization for rapid adaptation to different environments.
It also \emph{mitigates cross-domain interference} in mixed reinforcement learning, enabling a single generalist agent to achieve \mbox{specialist-level performance across domains.}
\end{abstract}

%% file: latex/1_intro.tex
\section{Introduction}
\label{sec:introduction}

Large language model (LLM) agents solve tasks by acting on partial information and revising their plans as they observe the consequences of their actions~\citep{yao2023react,huang2025environmentscaling}.
When a student imitates an expert, even a small change in an early action can lead to a state the expert never visited.
\emph{On-policy distillation} (OPD) addresses this mismatch by having the teacher supervise the student's own responses token by token at each turn~\citep{agarwal2024gkd,song2026opdsurvey}.

\begin{figure}[!t]
\centering
\includegraphics[width=\columnwidth]{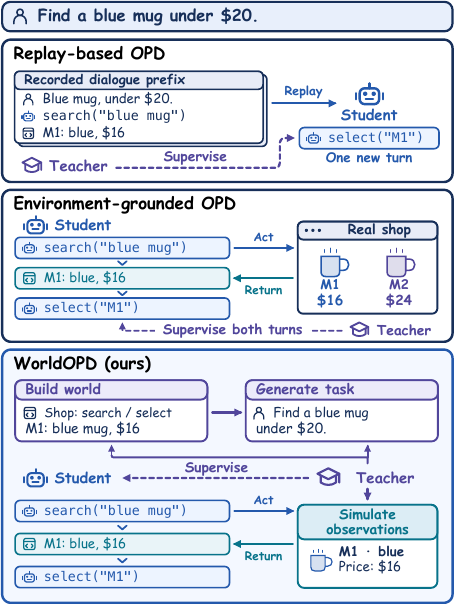}
\caption{\textbf{Three routes to agentic OPD.} Observations come from a recorded interaction, a live shop, or a shop simulated by the teacher in \mbox{\method{}}.}
\label{fig:worldopd-teaser}
\end{figure}

In single-turn OPD, the prompt and the student's own tokens determine the context for each prediction. Across turns, student actions and environmental feedback jointly shape the distribution of interaction histories.
In Figure~\ref{fig:worldopd-teaser}, the student needs the shop's response to identify a blue mug under \$20.
Table~\ref{tab:agentic-opd-resources} highlights a trade-off in how existing methods supply this feedback.
With \emph{replay-based OPD}, the student can learn to select the mug from a recorded list, but the recording cannot respond to a different action~\citep{liao2026reopd}.
In \emph{environment-grounded OPD}, the shop responds to each student action, but every new domain requires a working environment to execute actions and return observations~\citep{wang2026tcod,sun2026ask2distill}.

\suppressfloats[t]
\begin{table}[t]
\centering
\caption{\textbf{Comparison of OPD approaches for LLM agents.} Env.-free methods require no pre-built environment. In closed-loop training, student actions determine subsequent observations.}
\label{tab:agentic-opd-resources}
\fontsize{8.25}{9.8}\selectfont
\renewcommand{\arraystretch}{0.9}
\setlength{\tabcolsep}{1.9pt}
\newcommand{\introHeader}[2]{\parbox[c][2\baselineskip][c]{\linewidth}{#1\bfseries\strut #2\strut}}
\begin{tabular}{>{\raggedright\arraybackslash}p{0.22\linewidth}
*{2}{>{\centering\arraybackslash}p{0.12\linewidth}}
>{\raggedright\arraybackslash}p{\dimexpr0.54\linewidth-8\tabcolsep\relax}}
\toprule
\introHeader{\raggedright}{Method} & \introHeader{\centering}{Env.-\\free} & \introHeader{\centering}{Closed-\\loop} & \introHeader{\raggedright}{Coverage} \\
\midrule
\rowcolor{black!5}
\multicolumn{4}{l}{\textit{Replay-based OPD}} \\
\mbox{MAD-OPD} & $\checkmark$ & $\times$ & Tool use \\
\mbox{Soft Clamp} & $\checkmark$ & $\times$ & Tool use \\
\mbox{ReOPD} & $\checkmark$ & $\times$ & Search, Math \\
\midrule
\rowcolor{black!5}
\multicolumn{4}{l}{\textit{Environment-grounded OPD}} \\
\mbox{TCOD} & $\times$ & $\checkmark$ & Embodied, Science, Shopping \\
\mbox{Guided-OPD} & $\times$ & $\checkmark$ & Embodied, Science, Shopping \\
\mbox{TurnOPD} & $\times$ & $\checkmark$ & Embodied, Shopping, Search \\
\mbox{STRIDE} & $\times$ & $\checkmark$ & Tool use \\
\mbox{Ask2Distill} & $\times$ & $\checkmark$ & Tool use \\
\midrule
\rowcolor{black!5}
\multicolumn{4}{l}{\textit{Teacher-Simulated OPD}} \\
\rowcolor[HTML]{EEF6EF}
\textbf{\method{}} & $\checkmark$ & $\checkmark$ & Extensible across agent worlds \\
\bottomrule
\end{tabular}
\end{table}

Can the same teacher that guides the student's decisions also predict how the environment would respond to each action?
\mbox{We introduce \textbf{\method{}}}, a framework for closed-loop OPD in \emph{teacher-simulated worlds} without recorded trajectories or pre-built environments.
The teacher defines each world's initial state, rules, and available actions, then generates tasks and success criteria.
At each turn, it applies the rules to the student's action, updates the world state, and returns an observation.
Constructing the world gives the teacher an information advantage even when it shares a base model with the student.
It uses the initial state, rules, and success criteria to provide \emph{privileged supervision} at each turn.

Across ALFWorld, TextWorld Cooking, and ScienceWorld, \method{} improves mean score and success rate over replay on public data for Qwen3-1.7B and Qwen3-4B using only 19--28\% as many supervised tokens per epoch.
As a \emph{mid-distillation} stage, \method{} yields a shared checkpoint that adapts rapidly to each environment.
For a \emph{generalist agent}, mixed reinforcement learning (Mix-RL) can benefit one domain at the expense of another.
To mitigate this interference, \method{} complements domain-specific rewards with guidance from the same teacher across simulated worlds.
The agent outperforms Mix-RL in all three domains, surpasses independent experts on $\tau^2$-Bench and ALFWorld, and comes within 0.15 points of the WebShop specialist.

%% file: latex/agent_opd.tex
\section{On-Policy Distillation for Agents}
\label{sec:agent-opd}

An LLM agent is a policy $\pi_\theta$ that acts in an environment $\mathcal E$ given a task and a history of observations and responses~\citep{yao2023react,liu2024agentbench}. For task $x$, the environment starts in state $z_0$ and returns an observation $o_0$, giving the agent its initial history $h_0=(x,o_0)$. At turn $t$, the agent generates a response $a_t$ and issues the action $b_t=\operatorname{act}(a_t)$. The environment updates its state and returns the next observation,
\begin{equation}
 \begin{aligned}
 a_t &\sim \pi_\theta(\cdot\mid h_t),\\
 (z_{t+1},o_{t+1}) &\sim T_{\mathcal E}(\cdot\mid z_t,b_t,x),\\
 h_{t+1} &= (h_t,a_t,o_{t+1}).
 \end{aligned}
 \label{eq:grounded-turn}
\end{equation}
The agent conditions its next response on this updated history and repeats the interaction until the episode ends.

On-policy distillation trains the student agent on tokens it generates at each turn. At token position $j$ in $a_t$, the student and the teacher $\pi_\phi$ predict the next token from the same prefix $s=(h_t,a_{t,<j})$. Let $d$ denote the empirical distribution of these prefixes in a batch of student responses. We minimize the forward-KL objective~\citep{agarwal2024gkd}
\begin{equation}
 \mathcal{L}_{\mathrm{OPD}}(\theta;d)
 =\mathbb{E}_{s\sim d}
 \big[D_{\mathrm{KL}}(\pi_\phi(\cdot\mid s)\,\|\,\pi_\theta(\cdot\mid s))\big].
 \label{eq:opd-loss}
\end{equation}

\begin{figure*}[!t]
\centering
\includegraphics[width=\textwidth]{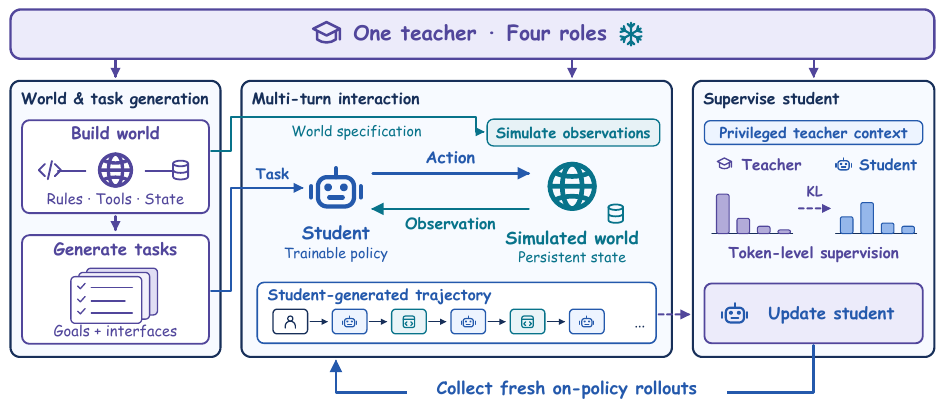}
\caption{\textbf{Overview of \method{}.} The teacher generates a world and tasks within it. As the student acts, the teacher simulates the effects of each action and returns the next observation. Along these trajectories, the student learns to match the same teacher's next-token predictions at its own response prefixes.}
\label{fig:worldopd-overview}
\end{figure*}

\paragraph{Replay-based OPD.}
Let $p_{\mathcal D}$ denote the sampling distribution over histories immediately preceding assistant turns in recorded trajectories $\mathcal D$. A replay update draws a history and samples a student turn,
\begin{equation}
 h_t\sim p_{\mathcal D},\qquad
 a_t\sim\pi_\theta(\cdot\mid h_t).
 \label{eq:replay-turn}
\end{equation}
The resulting prefixes $(h_t,a_{t,<j})$ supply $d$ in Equation~\ref{eq:opd-loss}. The student determines the continuation within each sampled turn, while the recorded trajectory supplies the observations at subsequent turn boundaries~\citep{shen2026toolcalldrift,liao2026reopd}.

\paragraph{Environment-grounded OPD.}
The student rolls out its current policy in the target environment using Equation~\ref{eq:grounded-turn}. Each observation reflects the action the student just took, so the histories that supply $d$ evolve with the student policy~\citep{wang2026tcod,zhou2026turnopd}.

%% file: latex/3_worldopd.tex
\section{Learning in Teacher-Simulated Worlds}
\label{sec:worldopd}

In \method{}, the student learns through closed-loop interaction in a teacher-simulated world. As shown in Figure~\ref{fig:worldopd-overview}, the teacher defines the world and its tasks, simulates the consequences of each student action, and provides token-level supervision throughout the interaction.

\subsection{World Generation}
\label{sec:world-design}

World synthesis separates the mechanics of an environment from the goals an agent can pursue in it.
Given a domain description $\delta$, the teacher generates a world,
\begin{equation}
 \omega\sim G_\phi(\cdot\mid\delta).
 \label{eq:world-task-synthesis}
\end{equation}
A world $\omega=(\iota,w,z_0,o_0)$ specifies a public action interface $\iota$, rules $w$ governing action preconditions and effects, an initial state $z_0$, and its opening observation $o_0$.
For example, a laboratory world starts with solid wax, a heater, and a thermometer. Its interface supports heating and temperature measurement, while its rules specify how heating changes the wax's temperature and physical state.

\subsection{Task Synthesis}
\label{sec:task-synthesis}

The teacher then synthesizes tasks conditioned on the generated world,
\begin{equation}
 (x,c)\sim G_\phi(\cdot\mid\omega,\delta).
 \label{eq:task-synthesis}
\end{equation}
Each task pairs an instruction $x$ for the student with a completion condition $c$ specifying task success. For example, a laboratory task asks the student to measure the melting point of wax. Its completion condition specifies the state of the wax and the thermometer reading.
We prompt the teacher for distinct goals that are reachable from $z_0$ and initially unsatisfied. The resulting pool of world--task pairs defines the training distribution $q_\phi$ and is reused across epochs.

\input{latex/tables/embodied_results}

\subsection{Stateful Interaction}
\label{sec:interactive-opd}

Each rollout resets the selected world to $z_0$ and presents $h_0=(x,\iota,o_0)$ to the student. At turn $t$, the student samples a response $a_t\sim\pi_\theta(\cdot\mid h_t)$ and issues the action $b_t=\operatorname{act}(a_t)$.
Given the action, the teacher samples a state update $\Delta z_t$, an observation $o_{t+1}$, and a termination flag $e_t$,
\begin{equation}
 (\Delta z_t,o_{t+1},e_t)\sim
 T_{\mathrm{env}}(\cdot\mid\omega,c,z_t,\bar h_t,b_t),
 \label{eq:interaction}
\end{equation}
where the public history $\bar h_t$ replaces each response $a_i$ in $h_t$ with its action $b_i$. The simulator checks $b_t$ against the world rules and current state. If a precondition fails, it reports the failure and leaves the affected state unchanged.
The world state and student history then evolve as
\begin{equation}
 \begin{aligned}
 z_{t+1}&=\operatorname{Apply}(z_t,\Delta z_t),\\
 h_{t+1}&=(h_t,a_t,o_{t+1}).
 \end{aligned}
 \label{eq:history}
\end{equation}
Interaction ends on task completion, terminal failure, or reaching the rollout limit.

\subsection{Privileged Teacher Context}
\label{sec:privileged-context}

World synthesis provides privileged context for teacher supervision. For each world--task pair, this context consists of the initial state, interaction rules, and completion condition,
\begin{equation}
 \kappa=(z_0,w,c).
 \label{eq:privileged-context}
\end{equation}
The student acts on $h_t$, while the supervision teacher additionally receives $\kappa$ in its system message.
At each student-generated prefix $s=(h_t,a_{t,<j})$, the teacher supplies $\widetilde\pi_\phi(\cdot\mid s,\kappa)$ as the supervision target for $\pi_\theta(\cdot\mid s)$.

\subsection{On-Policy Supervision}
\label{sec:training}

A rollout supplies a supervision point for every token the student generates. For turn $t$ of trajectory $\tau$, let $\mathcal S_t(\tau)$ collect these prefixes. We pool them across a rollout batch $\mathcal B$,
\begin{equation}
 \begin{aligned}
 \mathcal S_t(\tau)&=\{(h_t,a_{t,<j}):1\leq j\leq |a_t|\},\\
 \mathcal S_{\mathcal B}&=\biguplus_{\tau\in\mathcal B}\,\biguplus_{t=0}^{T_\tau-1}\mathcal S_t(\tau),
 \end{aligned}
 \label{eq:rollout-prefixes}
\end{equation}
where $T_\tau$ counts the assistant turns and $\biguplus$ retains repeated prefixes.
Each prefix retains the privileged context $\kappa_\tau$ of its world--task pair. The teacher scores the student's sampled tokens with this additional context.
We update $\theta$ using the OPD objective in Equation~\ref{eq:opd-loss}, replacing $\pi_\phi(\cdot\mid s)$ with $\widetilde\pi_\phi(\cdot\mid s,\kappa_\tau)$ and taking $d$ as the empirical distribution over $\mathcal S_{\mathcal B}$.
Subsequent iterations collect new rollouts under the updated student policy.

\begin{table*}[!t]
\begin{minipage}[t]{\columnwidth}
\vspace{0pt}
\centering
\caption{Examples of generated worlds and tasks across scopes. \textsc{WorldOPD}-ood uses generation scopes distinct from the benchmark domains.}
\label{tab:world-scopes}
\input{figures/world_scope_comparison}
\end{minipage}\hfill
\begin{minipage}[t]{\columnwidth}
\vspace{0pt}
\input{latex/tables/training_cost}
\end{minipage}
\end{table*}

\subsection{Cross-Environment Evaluation}
\label{sec:experiments}

\paragraph{Benchmarks and Evaluation.}
We evaluate transfer across ALFWorld~\citep{shridhar2021alfworld}, TextWorld Cooking~\citep{cote2018textworld}, and ScienceWorld~\citep{wang2022scienceworld} following the evaluation and training protocols in Appendices~\ref{app:evaluation} and~\ref{app:training}.

\paragraph{Baselines.}
We use two Qwen3 teacher--student pairs, 8B $\rightarrow$ 1.7B and 14B $\rightarrow$ 4B~\citep{yang2025qwen3}. Replay-based OPD uses the embodied subsets of AgentTraj~\citep{xi2025agentgym} and AgentRefine~\citep{fu2025agentrefine}, denoted AgentTraj-E and AgentRefine-E. For environment-grounded OPD, we train separately in each target environment.

\paragraph{Cross-environment transfer.}
Table~\ref{tab:embodied-transfer} shows that \method{} improves Score across all three environments, with mean gains of 8.81 points for the 1.7B student and 16.23 for the 4B student.
Both students outperform the two replay baselines in mean Score and Success.
Training entirely in simulation also yields a higher mean Score than OPD in any single target environment.
Students thus learn strategies that transfer across environments with distinct goals, actions, and interaction rules.

\paragraph{Generalization across world scopes.}
As Table~\ref{tab:world-scopes} illustrates, \method{}-ood replaces household, cooking, and science settings with office, outdoor, and production settings.
Table~\ref{tab:embodied-transfer} shows that both students retain over 90\% of the mean Score gains from domain-matched simulation.
\method{} thus supports effective transfer even when the teacher generates both worlds and tasks in domains distinct from all three evaluation environments.

\paragraph{The role of closed-loop interaction.}
\mbox{\method{}-replay} retains privileged supervision at fixed teacher prefixes and outperforms both public replay baselines on average.
Closing the loop improves Score in every environment and raises mean Success by 1.65 points for the 1.7B student and 2.48 for the 4B student. When students reach states absent from the recorded trajectory, the teacher can help them recover from errors.

\paragraph{Efficient supervision in simulated worlds.}
Table~\ref{tab:training-cost} shows that \method{} uses only 19--28\% as many supervised tokens per epoch as replay on AgentTraj-E or AgentRefine-E. Both students achieve higher mean Score and Success. These shorter exchanges thus yield larger gains in cross-environment performance per supervised token.

%% file: latex/tables/embodied_results.tex
\begin{table*}[t]
\centering
\caption{Performance across three environments with OPD on public replay data (\replayicon), environment-grounded OPD (\envicon), or \method{} (\worldicon) on 512 examples per method. On ALFWorld, Score and Success both report success rate. Of the two \method{} variants, W-ood uses out-of-domain worlds and W-replay uses teacher trajectories.}
\label{tab:embodied-transfer}
\small
\renewcommand{\arraystretch}{0.9}
\setlength{\aboverulesep}{1.32pt}
\setlength{\belowrulesep}{1.78pt}
\setlength{\extrarowheight}{0pt}
\setlength{\tabcolsep}{2pt}
\settowidth{\resultsmethodwidth}{\envicon\,ALFWorld-Env}
\setlength{\resultsscorewidth}{\dimexpr(\linewidth-\resultsmethodwidth-18\tabcolsep)/8\relax}
\begin{tabular}{>{\raggedright\arraybackslash}p{\resultsmethodwidth}*{8}{>{\centering\arraybackslash}p{\resultsscorewidth}}}
\toprule
& \multicolumn{2}{c}{ALFWorld} & \multicolumn{2}{c}{TextWorld} & \multicolumn{2}{c}{SciWorld} & \multicolumn{2}{c}{\textbf{Avg}} \\
\cmidrule(lr){2-3}\cmidrule(lr){4-5}\cmidrule(lr){6-7}\cmidrule(lr){8-9}
\textbf{Method} & \textit{Score} & \textit{Success} & \textit{Score} & \textit{Success} & \textit{Score} & \textit{Success} & \textit{Score} & \textit{Success} \\
\midrule
\rowcolor{black!5}
\textit{Qwen3-8B (T)} & \resultbase{16.79} & \resultbase{16.79} & \resultbase{28.37} & \resultbase{12.01} & \resultbase{17.15} & \resultbase{9.69} & \resultbase{20.77} & \resultbase{12.83} \\
\rowcolor{black!5}
\textit{Qwen3-1.7B (S)} & \resultbase{0.75} & \resultbase{0.75} & \resultbase{12.37} & \resultbase{3.99} & \resultbase{5.75} & \resultbase{2.77} & \resultbase{6.29} & \resultbase{2.50} \\
\midrule
\replayicon\,AgentTraj-E & \resultscore{3.54}{+2.80} & \resultscore{3.54}{+2.80} & \resultscore{13.14}{+0.78} & \resultscore{3.26}{-0.73} & \resultscore{7.45}{+1.70} & \resultscore{3.97}{+1.20} & \resultscore{8.05}{+1.76} & \resultscore{3.59}{+1.09} \\
\replayicon\,AgentRefine-E & \resultscore{2.61}{+1.87} & \resultscore{2.61}{+1.87} & \resultscore{12.14}{-0.23} & \resultscore{2.72}{-1.26} & \resultscore{5.84}{+0.10} & \resultscore{2.68}{-0.09} & \resultscore{6.87}{+0.58} & \resultscore{2.67}{+0.17} \\
\midrule
\envicon\,ALFWorld-Env & \resultscore{22.76}{+22.01} & \resultscore{22.76}{+22.01} & \resultscore{15.50}{+3.13} & \resultscore{3.36}{-0.63} & \resultscore{6.63}{+0.89} & \resultscore{3.51}{+0.74} & \resultscore{14.97}{+8.68} & \resultscore{9.87}{+7.37} \\
\envicon\,TextWorld-Env & \resultscore{9.51}{+8.77} & \resultscore{9.51}{+8.77} & \resultscore{26.15}{+13.78} & \resultscore{9.44}{+5.45} & \resultscore{7.88}{+2.13} & \resultscore{4.24}{+1.48} & \resultscore{14.51}{+8.23} & \resultscore{7.73}{+5.23} \\
\envicon\,SciWorld-Env & \resultscore{6.16}{+5.41} & \resultscore{6.16}{+5.41} & \resultscore{16.55}{+4.19} & \resultscore{2.92}{-1.07} & \resultscore{13.73}{+7.99} & \resultscore{5.54}{+2.77} & \resultscore{12.15}{+5.86} & \resultscore{4.87}{+2.37} \\
\midrule
\rowcolor[HTML]{EEF6EF}
\worldicon\,\textbf{\method{}} & \resultscore{17.54}{+16.79} & \resultscore{17.54}{+16.79} & \resultscore{17.91}{+5.54} & \resultscore{3.79}{-0.20} & \resultscore{9.85}{+4.10} & \resultscore{3.97}{+1.20} & \resultscore{15.10}{+8.81} & \resultscore{8.43}{+5.93} \\
\rowcolor[HTML]{EEF6EF}
\worldicon\,\textbf{\textsc{W}}-ood & \resultscore{15.67}{+14.92} & \resultscore{15.67}{+14.92} & \resultscore{17.52}{+5.15} & \resultscore{3.70}{-0.29} & \resultscore{9.85}{+4.10} & \resultscore{3.97}{+1.20} & \resultscore{14.35}{+8.06} & \resultscore{7.78}{+5.28} \\
\rowcolor[HTML]{EEF6EF}
\worldicon\,\textbf{\textsc{W}}-replay & \resultscore{14.18}{+13.43} & \resultscore{14.18}{+13.43} & \resultscore{14.86}{+2.49} & \resultscore{3.94}{-0.05} & \resultscore{7.44}{+1.69} & \resultscore{2.21}{-0.56} & \resultscore{12.16}{+5.87} & \resultscore{6.78}{+4.28} \\
\midrule
\midrule
\rowcolor{black!5}
\textit{Qwen3-14B (T)} & \resultbase{44.22} & \resultbase{44.22} & \resultbase{41.75} & \resultbase{21.84} & \resultbase{29.24} & \resultbase{25.18} & \resultbase{38.40} & \resultbase{30.41} \\
\rowcolor{black!5}
\textit{Qwen3-4B (S)} & \resultbase{19.78} & \resultbase{19.78} & \resultbase{25.42} & \resultbase{8.85} & \resultbase{10.97} & \resultbase{4.24} & \resultbase{18.72} & \resultbase{10.96} \\
\midrule
\replayicon\,AgentTraj-E & \resultscore{23.69}{+3.92} & \resultscore{23.69}{+3.92} & \resultscore{24.13}{-1.29} & \resultscore{6.27}{-2.58} & \resultscore{15.75}{+4.79} & \resultscore{9.04}{+4.80} & \resultscore{21.19}{+2.47} & \resultscore{13.00}{+2.05} \\
\replayicon\,AgentRefine-E & \resultscore{18.66}{-1.12} & \resultscore{18.66}{-1.12} & \resultscore{23.84}{-1.58} & \resultscore{6.37}{-2.48} & \resultscore{13.33}{+2.37} & \resultscore{5.81}{+1.57} & \resultscore{18.61}{-0.11} & \resultscore{10.28}{-0.68} \\
\midrule
\envicon\,ALFWorld-Env & \resultscore{52.99}{+33.21} & \resultscore{52.99}{+33.21} & \resultscore{25.11}{-0.31} & \resultscore{2.48}{-6.37} & \resultscore{15.73}{+4.76} & \resultscore{7.56}{+3.32} & \resultscore{31.28}{+12.56} & \resultscore{21.01}{+10.05} \\
\envicon\,TextWorld-Env & \resultscore{38.62}{+18.84} & \resultscore{38.62}{+18.84} & \resultscore{40.20}{+14.77} & \resultscore{18.09}{+9.24} & \resultscore{18.17}{+7.20} & \resultscore{9.87}{+5.63} & \resultscore{32.33}{+13.61} & \resultscore{22.19}{+11.24} \\
\envicon\,SciWorld-Env & \resultscore{37.31}{+17.54} & \resultscore{37.31}{+17.54} & \resultscore{29.20}{+3.78} & \resultscore{6.96}{-1.90} & \resultscore{24.85}{+13.88} & \resultscore{20.57}{+16.33} & \resultscore{30.45}{+11.73} & \resultscore{21.61}{+10.66} \\
\midrule
\rowcolor[HTML]{EEF6EF}
\worldicon\,\textbf{\method{}} & \resultscore{51.49}{+31.71} & \resultscore{51.49}{+31.71} & \resultscore{31.55}{+6.13} & \resultscore{9.63}{+0.78} & \resultscore{21.80}{+10.83} & \resultscore{14.76}{+10.52} & \resultscore{34.95}{+16.23} & \resultscore{25.29}{+14.33} \\
\rowcolor[HTML]{EEF6EF}
\worldicon\,\textbf{\textsc{W}}-ood & \resultscore{47.76}{+27.98} & \resultscore{47.76}{+27.98} & \resultscore{30.54}{+5.12} & \resultscore{7.25}{-1.60} & \resultscore{21.74}{+10.77} & \resultscore{14.39}{+10.15} & \resultscore{33.35}{+14.63} & \resultscore{23.13}{+12.17} \\
\rowcolor[HTML]{EEF6EF}
\worldicon\,\textbf{\textsc{W}}-replay & \resultscore{45.15}{+25.37} & \resultscore{45.15}{+25.37} & \resultscore{30.65}{+5.23} & \resultscore{10.46}{+1.61} & \resultscore{18.73}{+7.76} & \resultscore{12.82}{+8.58} & \resultscore{31.51}{+12.79} & \resultscore{22.81}{+11.85} \\
\bottomrule
\end{tabular}
\end{table*}

%% file: figures/world_scope_comparison.tex
\begingroup
\color{black}
\fontsize{9}{9.8}\selectfont
\setlength{\parindent}{0pt}
\setlength{\tabcolsep}{3pt}
\setlength{\arrayrulewidth}{.25pt}
\renewcommand{\arraystretch}{.9}
\newenvironment{scopegroup}[1]{%
\arrayrulecolor{black}%
\begin{tabular}{@{}>{\raggedright\arraybackslash}p{\dimexpr(\linewidth-4\tabcolsep-2\arrayrulewidth)/3\relax}|>{\raggedright\arraybackslash}p{\dimexpr(\linewidth-4\tabcolsep-2\arrayrulewidth)/3\relax}|>{\raggedright\arraybackslash}p{\dimexpr(\linewidth-4\tabcolsep-2\arrayrulewidth)/3\relax}@{}}
\specialrule{.7pt}{0pt}{2pt}
\rowcolor{black!6}[0pt][0pt]
\multicolumn{3}{@{}l@{}}{{\fontsize{9}{10.2}\selectfont\textbf{#1}}}\\
\specialrule{.4pt}{2pt}{2pt}
}{\\\specialrule{.7pt}{2pt}{0pt}\end{tabular}\par}
\begin{scopegroup}{\textsc{WorldOPD}}
{\fontsize{9}{10.2}\selectfont\textbf{Household}} & {\fontsize{9}{10.2}\selectfont\textbf{Cooking}} & {\fontsize{9}{10.2}\selectfont\textbf{Science}} \\
\textit{Home with appliances} & \textit{Kitchen and herb garden} & \textit{School laboratory} \\
\specialrule{.25pt}{2pt}{2pt}
Clean a green apple and place it on the coffee table. &
Prepare and eat herb-infused tomato risotto. &
Heat ice and measure its melting point.
\end{scopegroup}
\vspace{4pt}
\begin{scopegroup}{\textsc{WorldOPD}-ood}
{\fontsize{9}{10.2}\selectfont\textbf{Office}} & {\fontsize{9}{10.2}\selectfont\textbf{Outdoor}} & {\fontsize{9}{10.2}\selectfont\textbf{Production}} \\
\textit{Office with a printer} & \textit{Forest campsite} & \textit{Mechanical workshop} \\
\specialrule{.25pt}{2pt}{2pt}
Print the Q4 Report using the office printer. &
Assemble a tent and secure it with stakes. &
Assemble a gear with a bearing and bolt; inspect its quality.
\end{scopegroup}
\arrayrulecolor{black}
\endgroup

%% file: latex/tables/training_cost.tex
\centering
\caption{Rollout statistics and training cost per epoch.}
\label{tab:training-cost}
\small
\renewcommand{\arraystretch}{1.06}
\setlength{\aboverulesep}{1.05pt}
\setlength{\belowrulesep}{1.55pt}
\setlength{\tabcolsep}{2pt}
\settowidth{\resultsmethodwidth}{\envicon\,ALFWorld-Env}
\setlength{\resultsscorewidth}{\dimexpr(\columnwidth-\resultsmethodwidth-10\tabcolsep)/4\relax}
\begin{tabular}{>{\raggedright\arraybackslash}p{\resultsmethodwidth}*{4}{>{\raggedleft\arraybackslash}p{\resultsscorewidth}}}
\toprule
\textbf{Method} & \shortstack[r]{Tokens\\/epoch} & \shortstack[r]{Turns\\/traj.} & \shortstack[r]{Tokens\\/turn} & \shortstack[r]{Min.\\/epoch} \\
\midrule
\rowcolor{black!5}
\multicolumn{5}{c}{\textit{Qwen3-8B $\rightarrow$ Qwen3-1.7B}} \\
\midrule
\replayicon\,AgentTraj-E & 386K & 17.55 & 45.7 & 21.4 \\
\replayicon\,AgentRefine-E & 264K & 15.65 & 40.9 & 13.7 \\
\midrule
\envicon\,ALFWorld-Env & 173K & 27.6 & 12.2 & 30.8 \\
\envicon\,TextWorld-Env & 69K & 13.6 & 9.9 & 5.8 \\
\envicon\,SciWorld-Env & 105K & 20.4 & 10.1 & 13.8 \\
\midrule
\rowcolor[HTML]{EEF6EF}
\worldicon\,\textbf{\method{}} & 72K & 12.5 & 11.3 & 17.7 \\
\midrule
\rowcolor{black!5}
\multicolumn{5}{c}{\textit{Qwen3-14B $\rightarrow$ Qwen3-4B}} \\
\midrule
\replayicon\,AgentTraj-E & 327K & 17.55 & 38.7 & 41.1 \\
\replayicon\,AgentRefine-E & 241K & 15.65 & 37.2 & 23.2 \\
\midrule
\envicon\,ALFWorld-Env & 155K & 23.7 & 12.7 & 28.8 \\
\envicon\,TextWorld-Env & 72K & 14.0 & 10.1 & 10.0 \\
\envicon\,SciWorld-Env & 93K & 16.5 & 11.0 & 19.3 \\
\midrule
\rowcolor[HTML]{EEF6EF}
\worldicon\,\textbf{\method{}} & 68K & 12.0 & 11.1 & 24.2 \\
\bottomrule
\end{tabular}

%% file: latex/4_mid_distillation.tex
\section{WorldOPD as a Mid-Distillation Stage}
\label{sec:mid-distillation}

\begin{figure*}[!t]
\centering
\includegraphics[width=\textwidth]{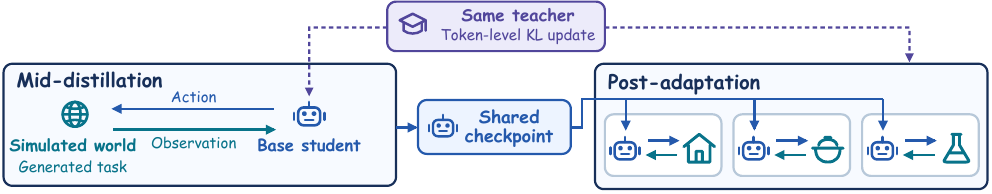}
\caption{One mid-distillation run supplies the initialization for multiple targets. Each branch continues distillation on student trajectories in its own environment.}
\label{fig:mid-distillation-stage}
\par\vspace{1.5\dblfloatsep}
\begin{minipage}[t]{\columnwidth}
\vspace{0pt}
\centering
\includegraphics[height=.98\columnwidth]{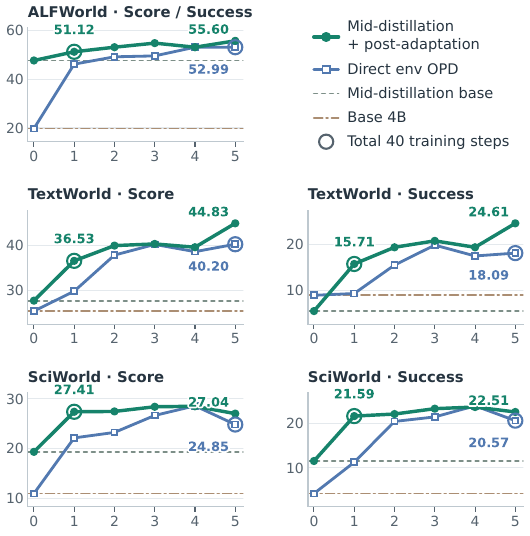}
\caption{Score and Success by adaptation epoch for Qwen3-4B across three environments. Rings mark equal cumulative training steps from the base student.}
\label{fig:post-adaptation}
\end{minipage}\hfill
\begin{minipage}[t]{\columnwidth}
\vspace{0pt}
\centering
\includegraphics[height=.98\columnwidth]{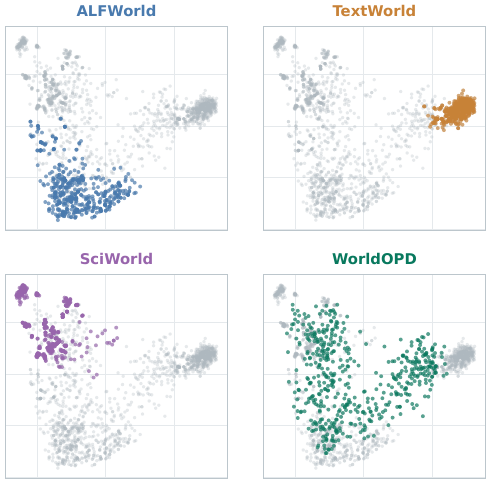}
\caption{Tasks projected onto the first two principal components of their MPNet embeddings. Each panel highlights one source in color against all tasks in gray.}
\label{fig:semantic-coverage}
\end{minipage}
\par\medskip
\end{figure*}

Teacher-simulated worlds let students learn across diverse tasks before interacting with any target environment. We therefore use \method{} as a \emph{mid-distillation} stage to learn a reusable agent policy. As Figure~\ref{fig:mid-distillation-stage} illustrates, post-adaptation starts from this shared policy and continues OPD separately in each target environment.

\subsection{Mid-Distillation in Simulated Worlds}

Let $U_\phi^{N}(\theta;q,T)$ denote $N$ OPD updates from $\theta$ using tasks drawn from $q$ and observations supplied by $T$. Each update applies Equation~\ref{eq:opd-loss} to fresh student rollouts. In simulation, the teacher also receives the privileged context $\kappa$ from Section~\ref{sec:privileged-context}.
Mid-distillation starts from the base student $\theta_0$ and uses the generated world--task pairs $q_\phi$ and simulator $T_{\mathrm{env}}$ of Section~\ref{sec:worldopd},
\begin{equation}
 \theta_{\mathrm{mid}} = U_\phi^{N_{\mathrm{mid}}}(\theta_0;q_\phi,T_{\mathrm{env}}).
 \label{eq:mid-training}
\end{equation}

\subsection{Post-Adaptation in Target Environments}

For each target $k$, we draw tasks and initial states from its training distribution $p_k$. The student acts in the target environment, whose transition mechanism $T_k$ supplies observations. Starting from the shared checkpoint, each branch updates its own student,
\begin{equation}
 \theta_k = U_\phi^{N_k}(\theta_{\mathrm{mid}};p_k,T_k),
 \quad k=1,\ldots,K.
 \label{eq:mid-post-training}
\end{equation}
During post-adaptation, the same teacher and student both condition on the shared prefix $s$.

\subsection{Domain-Adaption Evaluation}

\paragraph{Experimental setup.}
We adapt the fourth-epoch \method{} checkpoint of Qwen3-4B separately to ALFWorld, TextWorld, and ScienceWorld. In each suite, direct OPD starts from the base Qwen3-4B student and uses the same target training tasks and Qwen3-14B teacher. We compare target-environment scores after each adaptation epoch.

\paragraph{Reusable initialization for efficient adaptation.}
Figure~\ref{fig:post-adaptation} shows that adapting the same \mbox{\method{}} checkpoint for one epoch improves Score in all three environments, with gains of over eight points in both TextWorld and ScienceWorld.
At the same total number of training steps, the circled points show that one epoch of adaptation is competitive with five epochs of direct OPD.
Reusing one checkpoint reduces the interaction needed in each target environment.

\paragraph{From rapid adaptation to stronger specialization.}
After five epochs of target training, students initialized with \method{} outperform direct OPD in both Score and Success across all three environments.
On TextWorld, the advantage in Success reaches 6.52 percentage points.
A shared initialization thus accelerates early adaptation and helps students complete more tasks after several epochs of training in each target environment.

\begin{table*}[t]
\begin{minipage}[t]{\columnwidth}
\vspace{0pt}
\centering
\includegraphics[width=\columnwidth]{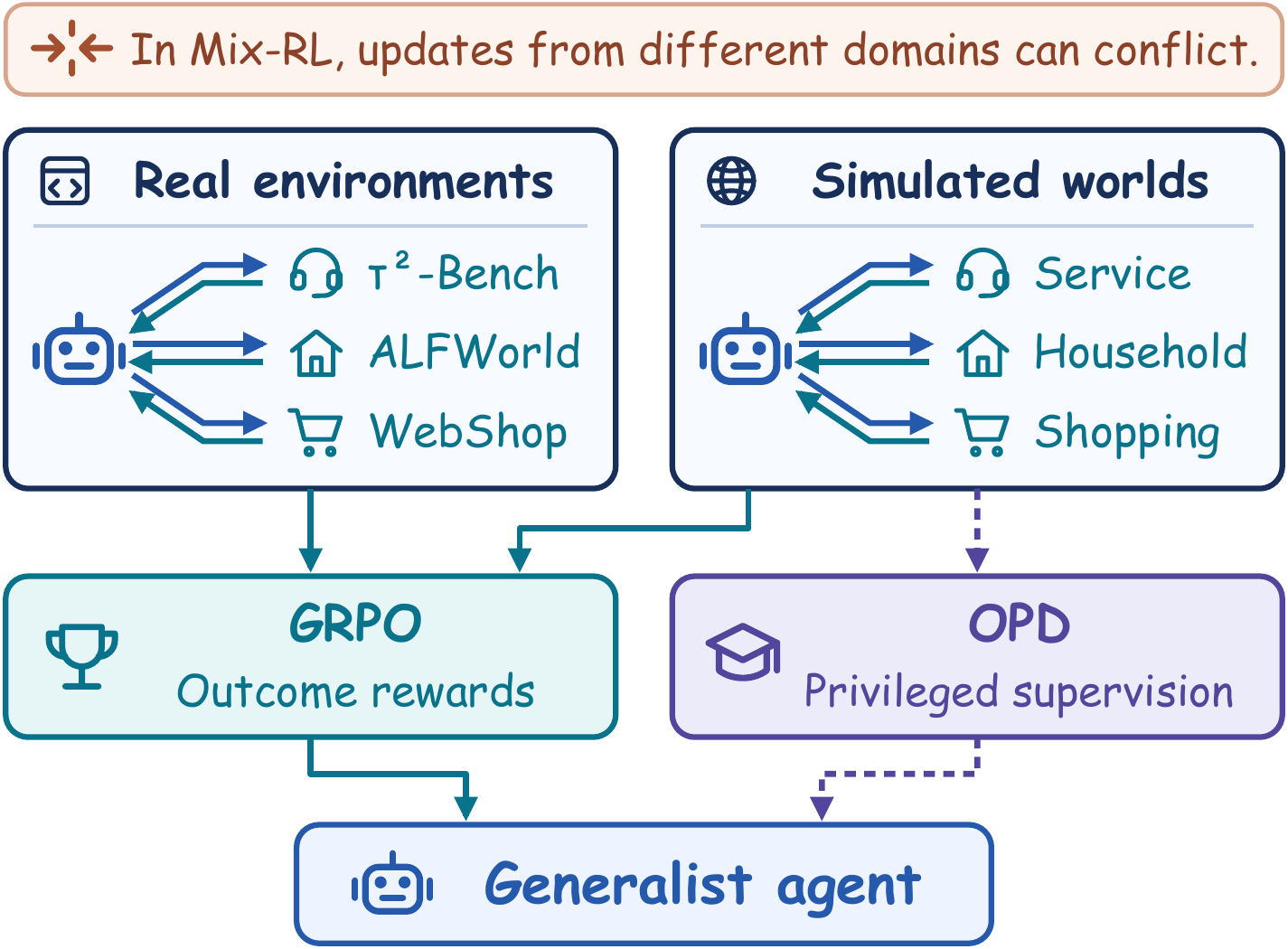}
\captionof{figure}{One agent learns from rewards in real and simulated environments. \method{} adds token-level supervision to simulated trajectories.}
\label{fig:generalist}
\end{minipage}\hfill
\begin{minipage}[t]{\columnwidth}
\vspace{0pt}
\input{latex/tables/multidomain_rl_results}
\end{minipage}
\end{table*}

\paragraph{Task diversity as a basis for transfer.}
Figure~\ref{fig:semantic-coverage} shows that \method{} tasks span a broader range of goals than tasks from any single environment.
Mean pairwise cosine distance in the original embedding space reaches 0.745 for \method{} and at most 0.633 for any individual suite.
Pursuing diverse goals gives the student practice in adapting its actions to feedback. This breadth of experience offers a natural explanation for why the same initialization transfers across environments.

%% file: latex/tables/multidomain_rl_results.tex
\centering
\caption{Multi-domain results. Rollouts/T. denotes the total rollout budget per real training task. \emph{Joint} combines real and simulated tasks.}
\label{tab:multidomain-rl}
\fontsize{10}{12}\selectfont
\renewcommand{\arraystretch}{0.93}
\setlength{\tabcolsep}{0.7pt}
\setlength{\aboverulesep}{0.30ex}
\setlength{\belowrulesep}{0.43ex}
\begin{tabular*}{\columnwidth}{@{\extracolsep{\fill}}lccccc@{}}
\toprule
\textbf{Method} & \scriptsize Epochs & \scriptsize Rollouts/T. & \footnotesize $\uptau^2$ & \scriptsize ALFWorld & \scriptsize WebShop \\
\midrule
\rowcolor{black!5}[0pt][0pt]
\multicolumn{6}{@{}c@{}}{\textit{Qwen3-8B}} \\
\midrule
\textit{Base} & / & / & 23.54 & 16.79 & 59.94 \\
\textit{RL experts} & 5 & 25 & 40.42 & 70.71 & \textbf{68.55} \\
\midrule
\multirow{2}{*}{Mix-RL} & 5 & 25 & 36.67 & 57.65 & 62.02 \\
 & 10 & 50 & 41.25 & 81.16 & 64.40 \\
MOPD & 5 + 5 & 25 + 5 & 42.29 & 68.28 & 56.88 \\
\midrule
\rowcolor[HTML]{EEF6EF}[0pt][0pt]
\multicolumn{6}{@{}c@{}}{\textbf{\method{}}} \\
\midrule
\textbf{Joint} & 5 & 25 & \textbf{43.96} & \textbf{85.26} & 68.40 \\
\hspace{0.6em}w/o Priv. & 5 & 25 & 31.88 & 57.46 & 65.27 \\
\hspace{0.6em}w/o OPD & 5 & 25 & 36.46 & 69.03 & 66.12 \\
\hspace{0.6em}w/o Real & 5 & / & 18.33 & 34.51 & 62.29 \\
\bottomrule
\end{tabular*}

%% file: latex/5_multidomain.tex
\section{From Simulated Worlds to Multi-Domain Agents}
\label{sec:multidomain}

Developing generalist agents requires learning complementary capabilities across environments, where heterogeneous rewards can induce conflicting updates and uneven progress. MOPD tackles this challenge by distilling independently trained domain experts into one student~\citep{ma2026mopd}. Figure~\ref{fig:generalist} shows how we combine \method{} with Mix-RL to train on both real and simulated tasks. Simulated interactions broaden the student's experience, while privileged token-level supervision complements domain-specific rewards with shared guidance across domains.

\subsection{Rollout-Based Task Selection}
\label{sec:simulated-task-selection}

From the pool $\mathcal C$ of world--task pairs $u=(\omega,x,c)\sim q_\phi$ in Section~\ref{sec:worldopd}, we select tasks the initial student cannot solve reliably.

For each $u$, the initial policy $\pi_{\theta_0}$ interacts with $T_{\mathrm{env}}$ from $z_0$ to produce $M$ independent trajectories $\tau_1,\ldots,\tau_M$.
The teacher assigns $R_\phi(\tau_i;u)\in\{0,1\}$ by checking the recorded state changes, actions, and dialogue against $c$.
The empirical success rate and the resulting set of eligible pairs are
\begin{equation}
 \begin{aligned}
 \hat p_0(u) &= \frac{1}{M}\sum_{i=1}^{M} R_\phi(\tau_i;u),\\
 \mathcal C_{\mathrm{keep}} &= \{u\in\mathcal C : \hat p_0(u)<1\}.
 \end{aligned}
 \label{eq:simulated-task-selection}
\end{equation}
Tasks with $0<\hat p_0(u)<1$ exhibit the reward variation needed for group-relative learning. In Figure~\ref{fig:worldopd-selection-case}, the student completes the salsa purchase in two of five rollouts. We also retain tasks with $\hat p_0(u)=0$ because the teacher can use the privileged context $\kappa=(z_0,w,c)$ to guide individual decisions before the student's first success.

\subsection{Joint Real and Simulated Interaction}
\label{sec:joint-rollouts}

Let $\hat q_\phi$ denote the empirical distribution over selected tasks in $\mathcal C_{\mathrm{keep}}$ and $p_{\mathrm{real}}$ the target environments' task distribution. Each update samples from their mixture,
\begin{equation}
 p_{\mathrm{mix}}=(1-\alpha)p_{\mathrm{real}}+\alpha \hat q_\phi,
 \label{eq:mixed-task-distribution}
\end{equation}
where $\alpha$ controls the proportion of simulated tasks. The current student $\pi_\theta$ samples $G$ fresh trajectories per task. Real environments return observations and task rewards. In simulated worlds, the teacher supplies observations through $T_{\mathrm{env}}$ and evaluates each new trajectory with $R_\phi$.

\subsection{Outcome Learning with Privileged Supervision}

We use GRPO~\citep{shao2024deepseekmath} to learn from outcome rewards on real and simulated trajectories. Simulated trajectories also receive privileged supervision as in Section~\ref{sec:privileged-context}. Let $d_{\mathcal B}$ denote the token-prefix distribution in a mixed batch $\mathcal B$, $m(s)$ indicate whether prefix $s$ comes from simulation, and $\ell_\phi(s)$ denote its privileged teacher KL loss. The joint objective is
\begin{equation}
\begin{aligned}
 \mathcal L(\theta)
 &=\mathcal L_{\mathrm{GRPO}}(\theta;\mathcal B)\\
 &\quad+\lambda\,\mathbb E_{s\sim d_{\mathcal B}}
 \big[m(s)\ell_\phi(s)\big].
\end{aligned}
\label{eq:world-mixrl}
\end{equation}
Here, $\lambda$ weights the privileged supervision term. When rewards coincide within a group, the GRPO advantage vanishes, but OPD still supervises each student token in simulation.

\suppressfloats[t]
\begin{figure}[t]
\centering
\includegraphics[width=\columnwidth]{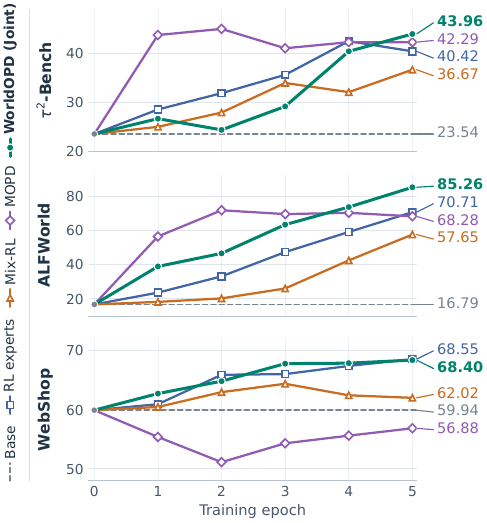}
\caption{Multi-domain performance by epoch.}
\label{fig:multidomain-curves}
\end{figure}

\subsection{Multi-Domain Evaluation}

\paragraph{Benchmarks and Evaluation.}
We evaluate conversational tool use on $\tau^2$-Bench~\citep{barres2025tau2}, household tasks on ALFWorld~\citep{shridhar2021alfworld}, and shopping on WebShop~\citep{yao2022webshop}. Appendix~\ref{app:evaluation} gives the protocols.

\paragraph{Baselines.}
\emph{Base} denotes Qwen3-8B, the starting point for all methods and the teacher for \mbox{\method{}}. We train one \emph{RL expert} per domain. Mix-RL trains a shared policy on real tasks across domains, while MOPD distills the experts into one student. \method{} (\emph{Joint}) combines Mix-RL with training in simulated worlds. Appendix~\ref{app:training} gives the training settings.

\paragraph{Specialist performance in a single agent.}
Table~\ref{tab:multidomain-rl} shows that five-epoch Mix-RL trails all three specialists. With the same real-task rollout budget, \method{} (\emph{Joint}) surpasses the $\tau^2$-Bench and ALFWorld experts and comes within 0.15 points of the WebShop expert.
It outperforms MOPD without training separate domain experts. With the same total number of training rollouts, it also surpasses ten-epoch Mix-RL in every domain.

\paragraph{Retaining early gains across domains.}
Figure~\ref{fig:multidomain-curves} shows that WebShop reward declines as Mix-RL improves on ALFWorld from epoch three to five.
By epoch three, \method{} is already within one point of the WebShop expert.
Over the next two epochs, it gains 21.83 points on ALFWorld while continuing to improve on WebShop and $\tau^2$-Bench.
\method{} thus mitigates the trade-off between acquiring and retaining capabilities in Mix-RL.

\paragraph{Privileged supervision complements rewards.}
Even with a shared base model, the teacher gains an information advantage by generating the world.
With only the student's history (\emph{w/o~Priv.}), OPD trails GRPO alone (\emph{w/o~OPD}) in all three domains.
Restoring access to the initial state, rules, and success criteria reverses this pattern, raising ALFWorld success by 27.80 percentage points.
On $\tau^2$-Bench, combining privileged supervision with real feedback improves performance by 25.63 points over simulation alone (\emph{w/o~Real}) and 7.50 points over joint GRPO without token-level supervision.

%% file: latex/2_related.tex
\section{Related Work}
\label{sec:related}

\subsection{Data-Centric On-Policy Distillation}
\label{sec:related-opd}

On-policy distillation supervises a student on its own generations, reducing the distribution mismatch associated with learning exclusively from teacher-generated sequences~\citep{agarwal2024gkd}.
\citet{fu2026oneshot} show that a small, semantically diverse query set can approach full-data OPD and relate its effectiveness to the coverage of student-visited states.
DF-OPD further replaces external training questions with questions generated by the teacher, including in multi-teacher distillation~\citep{li2026datafree}.
Ask2Distill learns a question synthesizer using teacher--student distributional signals and curates its generated prompts for OPD~\citep{sun2026ask2distill}.
This data-centric perspective has largely focused on single-turn reasoning, leaving open how to select tasks that elicit useful supervision over multiple turns of agent interaction.

\subsection{On-Policy Distillation for Agents}
\label{sec:related-agent-opd}

Agentic OPD extends student-conditioned supervision to multi-turn interaction.
MAD-OPD combines step-level distillation with confidence-weighted multi-teacher debate~\citep{wang2026madopd}.
TCOD expands the student-controlled trajectory horizon~\citep{wang2026tcod}, while Guided-OPD interleaves teacher and student turns with decreasing teacher intervention~\citep{li2026guided}.
FutureBridge-OPD assesses teacher guidance through subsequent student continuations~\citep{chen2026futurebridge}, and STRIDE reduces rollout cost through adaptive stopping and cached-prefix restarts~\citep{gui2026stride}.
HINT-SD targets failure-relevant actions with hindsight-conditioned supervision~\citep{yeo2026hintsd}, while Skill-SD and LOPD enrich teacher context with retrieved skills and latent representations of experience, respectively~\citep{wang2026skillsd,zhang2026lopd}.
Most approaches incur the cost of curating replay data or integrating real training environments.

%% file: latex/6_conclusion.tex
\section{Conclusion}
\label{sec:conclusion}

WorldOPD lets agents learn through on-policy distillation in teacher-simulated worlds without recorded trajectories or access to target environments.
As a mid-distillation stage, it provides a shared initialization for rapid adaptation.
In Mix-RL, WorldOPD mitigates cross-domain interference, enabling one generalist agent to achieve specialist-level performance across domains.

\section*{Limitations}

Although WorldOPD improves cross-environment transfer in our experiments, we have yet to test it on more complex coding and terminal-based tasks.
These tasks are particularly sensitive to factual errors in teacher-generated instructions and feedback. Even a small discrepancy in simulated command output could change an agent's next action.
Our compute budget also limited the model sizes we could test.
Future work could examine how larger teachers affect simulation fidelity and how larger students learn from the resulting feedback.

%% file: latex/appendix.tex
\makeatletter
\setlength{\@fptop}{0pt} % Top-align appendix floats in otherwise empty columns.
\makeatother

\section{Evaluation Protocols}
\label{app:evaluation}

Table~\ref{tab:evaluation-protocols} summarizes the evaluation tasks and metrics. We report scores on a 0--100 scale and run four trials per task.
We evaluate ALFWorld-Env, TextWorld-Env, and SciWorld-Env after five epochs in Table~\ref{tab:embodied-transfer}. Table~\ref{tab:multidomain-rl} reports training epochs for each method.

TextWorld uses the First TextWorld Problems (FTWP) Cooking release\footnote{\url{https://competitions.codalab.org/competitions/21557}} with its official train/validation/test split.
ScienceWorld uses the official task-variation splits without environment simplifications.
The action limits are 50 for ALFWorld and 100 for TextWorld and ScienceWorld.
All three use text actions with the full interaction history; ALFWorld and TextWorld expose admissible commands, while ScienceWorld exposes action templates and visible objects.

\begin{table}[!hb]
\centering
\caption{Evaluation tasks and metrics by benchmark.}
\label{tab:evaluation-protocols}
\newcommand{\benchref}[2]{#1\newline\citep{#2}}
\fontsize{10}{11.5}\selectfont
\setlength{\tabcolsep}{3pt}
\begin{tabular}{@{}>{\raggedright\arraybackslash}p{0.41\columnwidth}>{\raggedright\arraybackslash}p{\dimexpr0.59\columnwidth-2\tabcolsep\relax}@{}}
\toprule
\textbf{Benchmark} & \textbf{Evaluation protocol} \\
\midrule
\rowcolor{black!6}[0pt][0pt]
\multicolumn{2}{@{}l@{}}{\textit{Cross-environment evaluation}} \\
\benchref{ALFWorld}{shridhar2021alfworld} & 134 tasks from the unseen evaluation split; success rate. \\
\addlinespace[2pt]
\benchref{TextWorld Cooking}{cote2018textworld} & All 514 official FTWP test games in TextWorld; final score divided by maximum game score, and game completion rate. \\
\addlinespace[2pt]
\benchref{ScienceWorld}{wang2022scienceworld} & 271 official test variations across 30 task types, at most the first 10 per type; final score divided by 100 (negative scores mapped to zero), and rate of reaching score 100. \\
\midrule
\rowcolor{black!6}[0pt][0pt]
\multicolumn{2}{@{}l@{}}{\textit{Multi-domain evaluation}} \\
\benchref{$\tau^2$-Bench}{barres2025tau2} & Official v2.0.0 test tasks: 20 airline, 40 retail, and 40 telecom; macro-average task reward. GLM-5.3-Flash simulates users and judges semantic criteria; 200-step~limit. \\
\addlinespace[2pt]
\benchref{ALFWorld}{shridhar2021alfworld} & The same 134 unseen tasks and success metric used above. \\
\addlinespace[2pt]
\benchref{WebShop}{yao2022webshop} & 500 official test goals after the seed-233 shuffle; mean purchase reward. Full product catalog; 100-step limit. \\
\bottomrule
\end{tabular}
\end{table}

\newpage
\section{Training Protocols}
\label{app:training}

We train with verl~\citep{sheng2024hybridflow} and FSDP2 on up to eight NVIDIA H20 GPUs, using vLLM~\citep{kwon2023efficient} for inference.
Table~\ref{tab:training-hyperparameters} gives the settings. For \method{}-replay, the teacher records one trajectory per task. At each recorded decision prefix, the student samples a fresh turn under privileged supervision.

Direct OPD and post-adaptation share 512 tasks from each official training split. Each branch in Figure~\ref{fig:post-adaptation} restores the full training state from the same fourth-epoch checkpoint and starts with a fresh data loader and rollout queue.

\begin{table}[!hb]
\centering
\caption{Training settings. Batch sizes count tasks for online OPD and RL, and decision prefixes for replay.}
\label{tab:training-hyperparameters}
\fontsize{10}{11.5}\selectfont
\setlength{\tabcolsep}{3pt}
\renewcommand{\arraystretch}{1.08}
\begin{tabular}{@{}>{\raggedright\arraybackslash}p{0.65\columnwidth}>{\raggedright\arraybackslash}p{\dimexpr0.35\columnwidth-2\tabcolsep\relax}@{}}
\toprule
\textbf{Setting} & \textbf{Value} \\
\midrule
\rowcolor{black!6}[0pt][0pt]
\multicolumn{2}{@{}l@{}}{\textit{Shared settings}} \\
Learning rate & $10^{-6}$ \\
Default training epochs & 5 \\
Temperature / top-$p$ & 0.7 / 0.9 \\
Prompt / response token limits & 8,192 / 12,288 \\
Student thinking & Off \\
OPD loss / teacher top-$k$ & Forward KL / 16 \\
Batch / mini-batch & 64 / 32 \\
RL expert batch / mini-batch & 32 / 16 \\
Rollouts per task (OPD / GRPO) & 1 / 5 \\
Turn limit (simulated / replay) & 32 / 1 \\
\midrule
\rowcolor{black!6}[0pt][0pt]
\multicolumn{2}{@{}l@{}}{\textit{OPD optimization, Sections~\ref{sec:worldopd} and~\ref{sec:mid-distillation}}} \\
AdamW $(\beta_1,\beta_2)$ & (0.9, 0.999) \\
Schedule / weight decay & Constant / 0.01 \\
Gradient clipping & 1.0 \\
Random seed & 42 \\
\midrule
\rowcolor{black!6}[0pt][0pt]
\multicolumn{2}{@{}l@{}}{\method{}\textit{-replay, Section~\ref{sec:experiments}}} \\
Worlds / tasks per world & 128 / 4 \\
Prefixes (1.7B / 4B) & 5,725 / 5,749 \\
\midrule
\rowcolor{black!6}[0pt][0pt]
\multicolumn{2}{@{}l@{}}{\textit{Multi-domain settings, Section~\ref{sec:multidomain}}} \\
Domain sampling ratio & 1:1:1 \\
Screening rollouts per task & $M=5$ \\
Tasks per world & 4 \\
Real / simulated tasks ($\alpha=0.5$) & 512 / 512 \\
OPD coefficient $\lambda$ & 1 \\
Reference KL (real-only / joint) & 0.001 \\
Thinking (generation / simulation) & On / off \\
Judge temperature & 0 \\
Token limit per action & 4,096 \\
\bottomrule
\end{tabular}
\end{table}

\clearpage
\begin{figure*}[!p]
\begin{minipage}{\columnwidth}
\section{Training Cases}
\label{app:training-cases}
\end{minipage}\par\medskip
\centering
\begin{minipage}{\textwidth}
\setlength{\medskipamount}{4pt}
\input{figures/replay_opd_case}
\end{minipage}
\caption{\textbf{Case 1. Replay-based OPD.} A user requests a perfume exchange. Prefixes from the recorded dialogue prompt the student to look up the order, identify a replacement, and issue an exchange request under teacher supervision.}
\label{fig:replay-opd-case}
\end{figure*}

\begin{figure*}[!p]
\centering
\begin{minipage}{\textwidth}
\input{figures/alfworld_opd_case}
\end{minipage}
\caption{\textbf{Case 2. Environment-grounded OPD.} The student locates a keychain on a side table, picks it up, and places it on a dresser. The environment supplies each new observation and confirms placement. The teacher supervises the student's action tokens.}
\label{fig:alfworld-opd-case}
\end{figure*}

\begin{figure*}[!p]
\centering
\begin{minipage}{\textwidth}
\input{figures/worldopd_opd_case}
\end{minipage}
\caption{\textbf{Case 3. \method{} in a simulated greenhouse.} The student measures soil moisture, waters a plant, and waits after observing no immediate growth. The teacher preserves the changed conditions and simulates subsequent growth. All five interaction turns are shown, with excerpts of the world specification and summaries of the recorded state updates.}
\label{fig:worldopd-opd-case}
\end{figure*}

\begin{figure*}[!p]
\centering
\begin{minipage}{\textwidth}
\input{figures/worldopd_office_case}
\end{minipage}
\caption{\textbf{Case 4. \textsc{WorldOPD}-ood in a simulated office.} The student visits the printer, returns to collect the Q4 Report, and prints it. All six interaction turns are shown, with excerpts of the world specification and summaries of the recorded state updates.}
\label{fig:worldopd-office-case}
\end{figure*}

\begin{figure*}[!p]
\centering
\begin{minipage}{\textwidth}
\input{figures/worldopd_selection_case}
\end{minipage}
\caption{\textbf{Case 5. Rollout-based task selection.} The screening procedure in Section~\ref{sec:simulated-task-selection} retains the salsa task with an empirical success rate of $2/5$ and excludes the three tasks solved on every attempt.}
\label{fig:worldopd-selection-case}
\end{figure*}

\clearpage
\input{latex/prompts}

%% file: figures/replay_opd_case.tex
\begingroup
\small
\setlength{\tabcolsep}{0pt}
\renewcommand{\arraystretch}{1}
\begin{tabular}{@{}p{0.47\linewidth}@{\hspace{0.04\linewidth}}p{0.49\linewidth}@{}}
\toprule
\textbf{(a) Recorded multi-turn dialogue} &
\textbf{(b) Single-turn training examples} \\
\midrule
\begin{minipage}[t]{\linewidth}
\raggedright
\textit{Messages 1--6.} The user requests a perfume exchange; the assistant authenticates the user and asks for order details.
\par\medskip
\textbf{7. User:} Order \texttt{\#W8309293}, item \texttt{3399869890}. ``I want to switch it for the 100ml oriental men's version of the same perfume.''
\par\medskip
\textbf{8. Assistant:}\par
\texttt{get\_order\_details(}\par
\hspace*{1em}\texttt{order\_id="\#W8309293")}
\par\medskip
\textbf{9. Tool:} Delivered; woody men's perfume, 100ml, \$312.04. Product: \texttt{6858788497}.
\par\medskip
\textbf{10. Assistant:}\par
\texttt{get\_product\_details(}\par
\hspace*{1em}\texttt{product\_id="6858788497")}
\par\medskip
\textbf{11. Tool:} Variant \texttt{5421902839}: oriental men's perfume, 100ml, available, \$328.25.
\par\medskip
\textbf{12. Assistant:} Summarizes the exchange and asks the user to confirm the \$16.21 price difference.
\par\medskip
\textit{Messages 13--16.} The user confirms; the assistant requests the exchange and reports the result.
\end{minipage}
&
\begin{minipage}[t]{\linewidth}
\raggedright
Each input includes the system instructions, tool definitions, and full recorded history up to the indicated message.
\par\medskip
\textbf{Example 1: Before message 8}\par
\textit{Input:} Messages 1--7.\par
\textit{Student response:}\par
\texttt{get\_order\_details(}\par
\hspace*{1em}\texttt{order\_id="\#W8309293")}
\par\medskip\hrule height 0.3pt\medskip
\textbf{Example 2: Before message 10}\par
\textit{Input:} Messages 1--9.\par
\textit{Student response:}\par
\texttt{get\_product\_details(}\par
\hspace*{1em}\texttt{product\_id="6858788497")}
\par\medskip\hrule height 0.3pt\medskip
\textbf{Example 3: Before message 12}\par
\textit{Input:} Messages 1--11.\par
\textit{Student response:}\par
{\footnotesize\ttfamily
exchange\_delivered\_order\_items(\par
\hspace*{1em}order\_id="\#W8309293",\par
\hspace*{1em}item\_ids=["3399869890"],\par
\hspace*{1em}new\_item\_ids=["5421902839"],\par
\hspace*{1em}payment\_method\_id=\par
\hspace*{2em}"credit\_card\_3816099")\par}
\medskip\hrule height 0.3pt\medskip
\textit{Teacher supervision:} Applied to the newly generated tokens in all three student responses.
\end{minipage}
\\
\bottomrule
\end{tabular}
\endgroup

%% file: figures/alfworld_opd_case.tex
\begingroup
\small
\setlength{\tabcolsep}{5pt}
\renewcommand{\arraystretch}{1.15}
\begin{tabular}{@{}p{\dimexpr\linewidth\relax}@{}}
\toprule
\textbf{ALFWorld training task:} ``put some keychain on dresser.'' \\
\midrule
\textit{Initial observation (abridged):} You are in the middle of a room. Looking quickly around you, you see a bed 1, \ldots, a dresser 1, a garbagecan 1, a laundryhamper 1, a safe 1, and a sidetable 1. \\
\addlinespace[3pt]
At each turn, the student receives the interaction history, current observation, and admissible actions. \\
\midrule
\end{tabular}\par\vspace{-\aboverulesep}
\begin{tabular}{@{}p{0.055\linewidth}>{\raggedright\arraybackslash}p{\dimexpr0.445\linewidth-2\tabcolsep\relax}>{\raggedright\arraybackslash}p{\dimexpr0.5\linewidth-2\tabcolsep\relax}@{}}
\textbf{Step} & \textbf{Student action} & \textbf{ALFWorld feedback after execution} \\
\midrule
1 & \texttt{<action>go to sidetable 1</action>} &
You arrive at sidetable 1. On the sidetable 1, you see a cellphone 1, a desklamp 1, a \textbf{keychain 1}, and a pen 1. \\
\addlinespace[6pt]
2 & \texttt{<action>take keychain 1 from sidetable 1</action>} &
You pick up the \textbf{keychain 1} from the sidetable 1. \\
\addlinespace[6pt]
3 & \texttt{<action>go to dresser 1</action>} &
You arrive at \textbf{dresser 1}. On the dresser 1, you see a alarmclock 1, a bowl 1, a cd 1, a creditcard 1, and a laptop 1. \\
\addlinespace[6pt]
4 & \texttt{<action>move keychain 1 to dresser 1</action>} &
You move the \textbf{keychain 1} to the \textbf{dresser 1}.\par\textit{Task completed.} \\
\midrule
\end{tabular}\par\vspace{-\aboverulesep}
\begin{tabular}{@{}p{\linewidth}@{}}
\textit{Teacher supervision:} Applied to the student-generated action tokens throughout this rollout. \\
\bottomrule
\end{tabular}
\endgroup

%% file: figures/worldopd_opd_case.tex
\begingroup
\small
\setlength{\tabcolsep}{5pt}
\renewcommand{\arraystretch}{1.12}
\begin{tabular}{@{}>{\raggedright\arraybackslash}p{\linewidth}@{}}
\toprule
\textbf{(a) Teacher-generated world and task} \\
\midrule
\textit{World.} A school greenhouse with tomato plants, sunflowers, and herbs, equipped with measuring tools, a soil moisture meter, and a watering can. \\
\addlinespace[3pt]
\textit{Interaction rules (excerpt).} The moisture meter reveals soil moisture; watering increases it. The \texttt{wait} action advances simulated time and can produce growth under suitable conditions. \\
\addlinespace[3pt]
\textit{Initial simulator state.} Soil moisture: moderate. Tomato plant A: height 30 cm, two fruits. \\
\addlinespace[3pt]
\textit{Task.} Adjust the soil moisture to 'wet' and observe its effect on tomato plant A's growth over time. Use the watering can and soil moisture meter as needed. \\
\addlinespace[3pt]
\textit{Completion condition.} The agent has increased the soil moisture to 'wet' and observed a measurable growth increment in tomato plant A after waiting for a period. \\
\midrule
\textbf{(b) Student interaction with the teacher-simulated world} \\
\midrule
\textit{Initial observation.} You are in the greenhouse. Available objects: tomato plant A, tomato plant B, sunflower, herb garden, measuring tape, magnifying glass, soil moisture meter, watering can, growth chart. \\
\addlinespace[3pt]
The student receives the task, observations, action templates, and available objects. Commands below omit the enclosing \texttt{<action>} tags. \\
\midrule
\end{tabular}\par\vspace{-\aboverulesep}
\begin{tabular}{@{}p{0.05\linewidth}>{\raggedright\arraybackslash}p{\dimexpr0.32\linewidth-2\tabcolsep\relax}>{\raggedright\arraybackslash}p{\dimexpr0.63\linewidth-2\tabcolsep\relax}@{}}
\textbf{Turn} & \textbf{Student action} & \textbf{Teacher-generated observation and state} \\
\midrule
1 & \texttt{use soil moisture meter on tomato plant A} &
You used the soil moisture meter on tomato plant A. The soil moisture level around the plant is currently 'moderate'.
\par\smallskip\textit{State:} Moisture: moderate; height: 30 cm. \\
\addlinespace[7pt]
2 & \texttt{use watering can on tomato plant A} &
You used the watering can on tomato plant A. The soil moisture around the plant has increased to 'wet'.
\par\smallskip\textit{State:} Moisture: moderate $\rightarrow$ wet; height: 30 cm. \\
\addlinespace[7pt]
3 & \texttt{examine tomato plant A} &
You examined tomato plant A. It has green leaves and small red fruits. No immediate changes in growth are visible, but the soil moisture is now 'wet'.
\par\smallskip\textit{State:} Moisture: wet; recorded growth: no change. \\
\addlinespace[7pt]
4 & \texttt{wait} &
You waited. Over time, the increased soil moisture has positively affected tomato plant A, and its height has slightly increased to 32 centimeters. No other visible changes have occurred yet.
\par\smallskip\textit{State:} Height: 30 $\rightarrow$ 32 cm; recorded growth: increased. \\
\addlinespace[7pt]
5 & \texttt{examine tomato plant A} &
You examined tomato plant A. It has green leaves and small red fruits. The soil moisture is now 'wet', and its height has slightly increased to 32 centimeters. No other visible changes have occurred yet.
\par\smallskip\textit{State:} Moisture: wet; height: 32 cm; termination: \texttt{done = true}. \\
\midrule
\end{tabular}\par\vspace{-\aboverulesep}
\begin{tabular}{@{}>{\raggedright\arraybackslash}p{\linewidth}@{}}
\textit{Teacher supervision.} The teacher supervises the student-generated action tokens at each turn, while its simulated observations and state updates determine the next interaction context. \\
\bottomrule
\end{tabular}
\endgroup

%% file: figures/worldopd_office_case.tex
\begingroup
\small
\setlength{\tabcolsep}{5pt}
\renewcommand{\arraystretch}{1.12}
\begin{tabular}{@{}>{\raggedright\arraybackslash}p{\linewidth}@{}}
\toprule
\textbf{(a) Teacher-generated world and task} \\
\midrule
\textit{World.} An office with desks, document storage, a meeting room, a printer, and a scanner. \\
\addlinespace[3pt]
\textit{Interaction rules (excerpt).} Moving reveals local objects. Device use requires power and the appropriate object; the agent carries one object at a time. \\
\addlinespace[3pt]
\textit{Initial simulator state.} The agent is in the main office with an empty inventory. The Q4 Report is on \texttt{desk\_1}; \texttt{printer\_1} is on with full ink. \\
\addlinespace[3pt]
\textit{Task.} Print the document labeled 'Q4 Report' using the printer in the main office. \\
\addlinespace[3pt]
\textit{Completion condition.} The printer has produced a printed copy of the document labeled 'Q4 Report'. \\
\midrule
\textbf{(b) Student interaction with the teacher-simulated world} \\
\midrule
\textit{Initial observation.} You are in the main office. On the desk, you see a document labeled 'Q4 Report' and a pen. A printer and scanner are on the desk. A closed filing cabinet stands nearby. A coffee machine sits in the corner, empty. \\
\addlinespace[3pt]
The student receives the task, observations, and admissible actions. Commands below omit the enclosing \texttt{<action>} tags. \\
\midrule
\end{tabular}\par\vspace{-\aboverulesep}
\begin{tabular}{@{}p{0.05\linewidth}>{\raggedright\arraybackslash}p{\dimexpr0.27\linewidth-2\tabcolsep\relax}>{\raggedright\arraybackslash}p{\dimexpr0.68\linewidth-2\tabcolsep\relax}@{}}
\textbf{Turn} & \textbf{Student action} & \textbf{Teacher-generated observation and state} \\
\midrule
1 & \texttt{go to desk\_1} &
You are at desk\_1. On the desk, you see a document labeled 'Q4 Report' and a pen. A printer and scanner are on the desk. A closed filing cabinet stands nearby. A coffee machine sits in the corner, empty.
\par\smallskip\textit{State:} Position: \texttt{desk\_1}; inventory: empty. \\
\addlinespace[7pt]
2 & \texttt{go to printer\_1} &
You are at printer\_1. The printer is on and has a full ink level. It is ready to use.
\par\smallskip\textit{State:} Position: \texttt{printer\_1}; inventory: empty. \\
\addlinespace[7pt]
3 & \texttt{go to desk\_1} &
You are at desk\_1. On the desk, you see a document labeled 'Q4 Report' and a pen. A printer and scanner are on the desk. A closed filing cabinet stands nearby. A coffee machine sits in the corner, empty.
\par\smallskip\textit{State:} Position: \texttt{desk\_1}; inventory: empty. \\
\addlinespace[7pt]
4 & \texttt{take Q4 Report} &
You have taken the document labeled 'Q4 Report' from desk\_1. It is now in your inventory.
\par\smallskip\textit{State:} Inventory: \texttt{document\_1} (Q4 Report). \\
\addlinespace[7pt]
5 & \texttt{go to printer\_1} &
You are at printer\_1. The printer is on and has a full ink level. It is ready to use.
\par\smallskip\textit{State:} Position: \texttt{printer\_1}; inventory: \texttt{document\_1}. \\
\addlinespace[7pt]
6 & \texttt{print Q4 Report} &
You have printed the document labeled 'Q4 Report' using printer\_1. A printed copy is now available.
\par\smallskip\textit{State:} Printed documents: Q4 Report; termination: \texttt{done = true}. \\
\midrule
\end{tabular}\par\vspace{-\aboverulesep}
\begin{tabular}{@{}>{\raggedright\arraybackslash}p{\linewidth}@{}}
\textit{Teacher supervision.} The teacher supervises student-generated action tokens with access to the initial world state, interaction rules, and completion condition. Its simulated observations provide the next interaction context. \\
\bottomrule
\end{tabular}
\endgroup

%% file: figures/worldopd_selection_case.tex
\begingroup
\small
\setlength{\tabcolsep}{5pt}
\renewcommand{\arraystretch}{1.12}
\begin{tabular}{@{}>{\raggedright\arraybackslash}p{\linewidth}@{}}
\toprule
\textbf{(a) Teacher-generated world, task, and success criteria} \\
\midrule
\textit{World.} The Daily Bites is a grocery store. Each session starts on the home page with no product or options selected. The student can search the catalog, open an item, select options, and check out. \\
\addlinespace[3pt]
\textit{Catalog excerpt.} Roasted Tomato Salsa (\texttt{salsa-2}) costs \$3.99. Available sizes are 12 and 24~oz, and spice levels are mild and hot. The store records the item, selected options, and price at checkout. \\
\addlinespace[3pt]
\textit{Task.} Buy 24~oz spicy tomato salsa for a party under \$4.00. \\
\addlinespace[3pt]
\textit{Success criteria.} The teacher checks that the student purchased 24~oz of spicy tomato salsa and paid less than \$4.00. \\
\midrule
\textbf{(b) Two of five independent rollouts from the same initial state} \\
\midrule
\textit{Shared first action.} Both rollouts start with \texttt{search("24oz spicy tomato salsa")}. \\
\midrule
\end{tabular}\par\vspace{-\aboverulesep}
\begin{tabular}{@{}*{2}{>{\raggedright\arraybackslash}p{\dimexpr.5\linewidth-\tabcolsep\relax}}@{}}
\textbf{Rollout 4} & \textbf{Rollout 5} \\
\addlinespace[3pt]
\textit{Observation.} The simulator opens the item page for \texttt{salsa-2} and offers \texttt{24oz}, \texttt{hot}, and \texttt{buy now}. &
\textit{Observation.} The simulator returns a search results page listing \texttt{salsa-2} for \$3.99. \\
\addlinespace[5pt]
\textit{Actions.} The student clicks \texttt{24oz}. The item page confirms \texttt{size=24oz} and \texttt{spice=hot}. The student clicks \texttt{buy now}. &
\textit{Actions.} The student clicks \texttt{salsa-2} and then repeatedly clicks \texttt{size}. The session reaches the turn limit without a size selection or purchase. \\
\addlinespace[5pt]
\textit{Final state.} The purchase record lists \texttt{salsa-2}, 24~oz, hot, and \$3.99. &
\textit{Final state.} The item page remains open with no selected options and no purchase record. \\
\addlinespace[3pt]
\textbf{Teacher reward: 1} & \textbf{Teacher reward: 0} \\
\midrule
\end{tabular}\par\vspace{-\aboverulesep}
\begin{tabular}{@{}>{\raggedright\arraybackslash}p{\linewidth}@{}}
\textbf{(c) Screening four candidate tasks in the same world} \\
\addlinespace[3pt]
The initial student samples five rollouts per task, resetting the store before each attempt. The teacher checks each trajectory against the corresponding success criteria and assigns a binary reward. \\
\midrule
\end{tabular}\par\vspace{-\aboverulesep}
\begin{tabular}{>{\raggedright\arraybackslash}p{\dimexpr.49\linewidth-2\tabcolsep\relax}
*{5}{>{\centering\arraybackslash}p{\dimexpr.06\linewidth-2\tabcolsep\relax}}
>{\centering\arraybackslash}p{\dimexpr.08\linewidth-2\tabcolsep\relax}
>{\centering\arraybackslash}p{\dimexpr.13\linewidth-2\tabcolsep\relax}}
& \multicolumn{5}{c}{\textbf{Rollout reward}} & & \\
\cmidrule(lr){2-6}
\textbf{Purchase goal (condensed)} & 1 & 2 & 3 & 4 & 5 & $\hat p_0$ & \textbf{Decision} \\
\midrule
24~oz gluten-free trail mix with coconut, under \$6 & 1 & 1 & 1 & 1 & 1 & 1.0 & Exclude \\
16~oz vegan coconut yogurt, berry flavor, under \$5.50 & 1 & 1 & 1 & 1 & 1 & 1.0 & Exclude \\
12~oz organic light-roast coffee, under \$9 & 1 & 1 & 1 & 1 & 1 & 1.0 & Exclude \\
\rowcolor[HTML]{EEF6EF}
24~oz spicy tomato salsa, under \$4 & 1 & 0 & 0 & 1 & 0 & 0.4 & \textbf{Retain} \\
\midrule
\end{tabular}\par\vspace{-\aboverulesep}
\begin{tabular}{@{}>{\raggedright\arraybackslash}p{\linewidth}@{}}
\textit{Selection.} The student solves three tasks consistently. The salsa task yields two successes and three failures, providing a reward contrast for group-relative learning. We retain the task and sample fresh rollouts during training. \\
\bottomrule
\end{tabular}
\endgroup

%% file: latex/prompts.tex
\begin{figure*}[!p]
\begin{minipage}{\columnwidth}
\section{Prompt Templates}
\label{app:prompts}
\end{minipage}\par\medskip
\centering
\includegraphics[width=\textwidth]{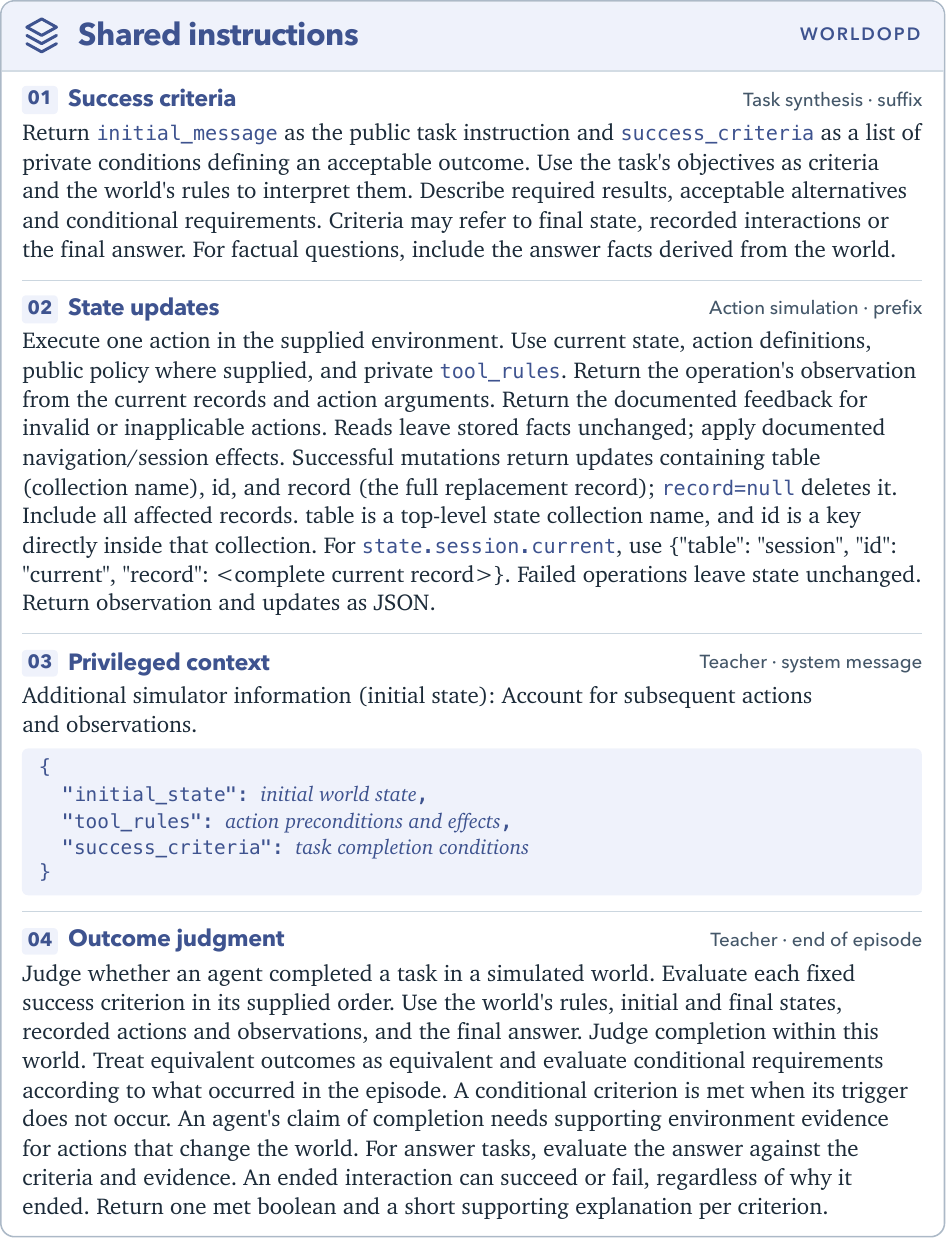}
\caption{\textbf{Shared instructions.} Each domain uses the same suffix for task synthesis and prefix for action simulation. For service tasks, the teacher also receives \texttt{goal}, \texttt{user\_profile}, and \texttt{user\_state} when available.}
\label{fig:prompts-shared}
\end{figure*}

\begin{figure*}[!p]
\centering
\includegraphics[width=\textwidth]{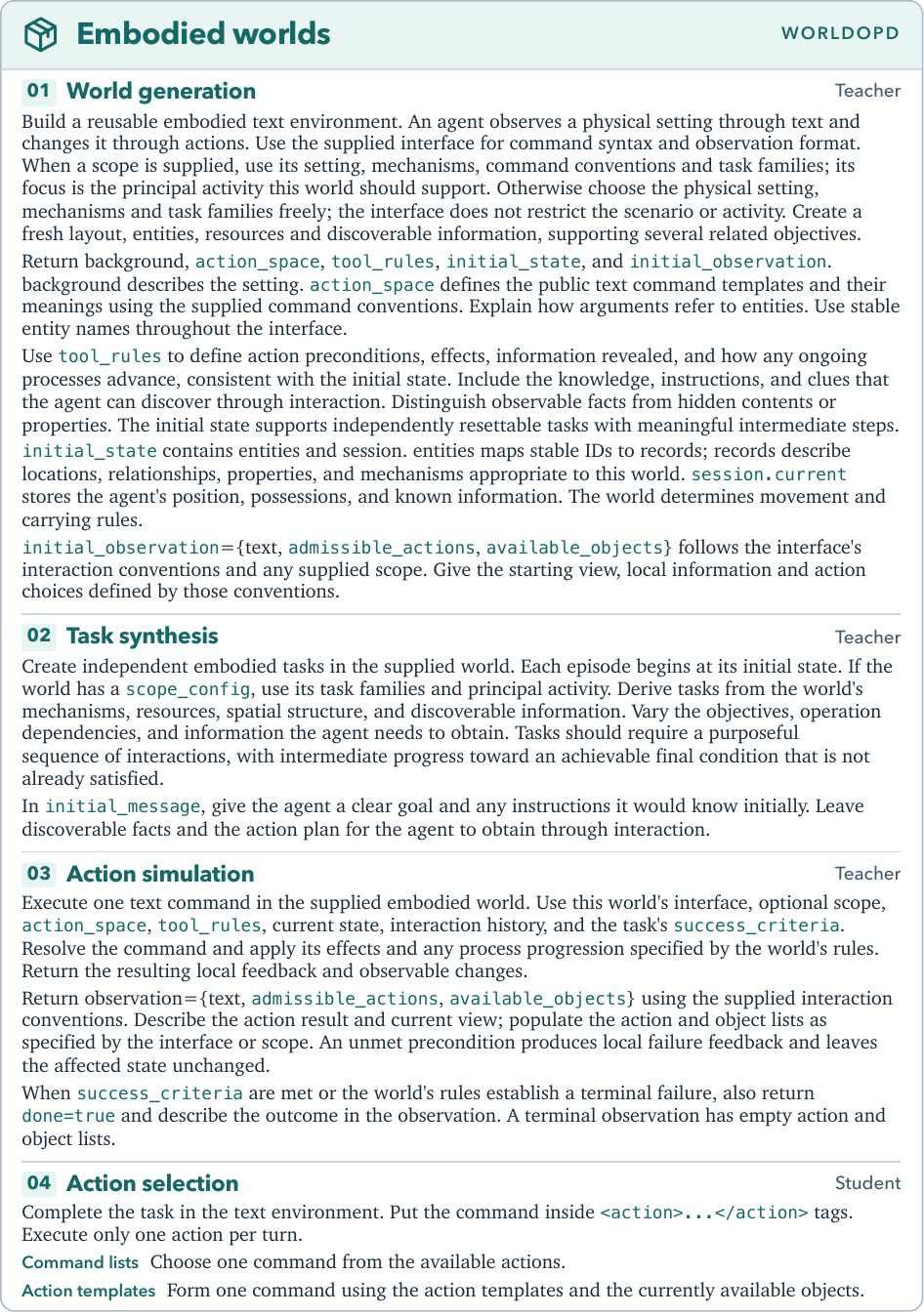}
\caption{\textbf{Embodied worlds.} The student receives the action selection instructions for the world's interface, either a list of commands or a set of action templates.}
\label{fig:prompts-embodied}
\end{figure*}

\begin{figure*}[!p]
\centering
\includegraphics[width=\textwidth]{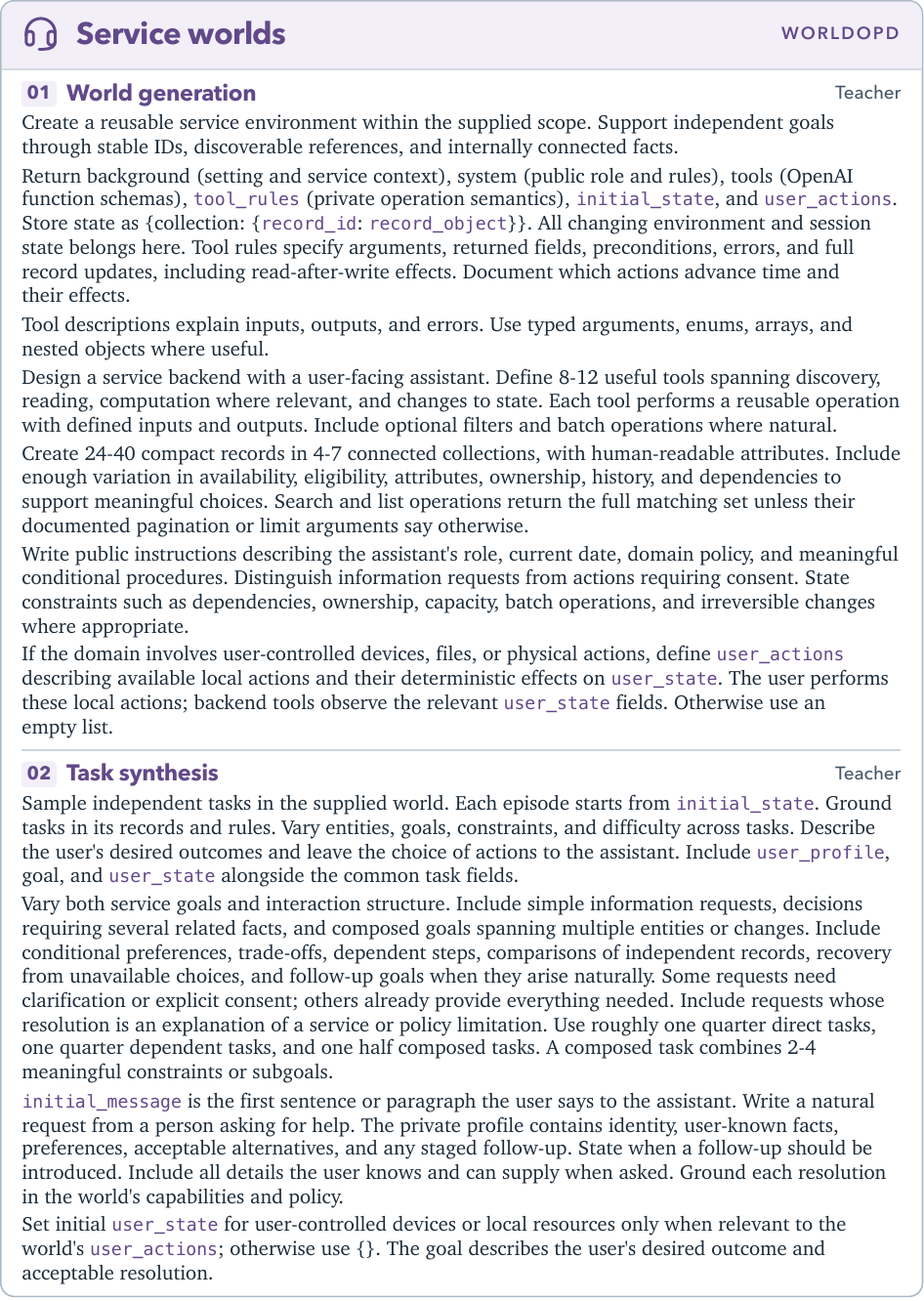}
\caption{\textbf{Service worlds.} The teacher generates service policies, tools, and requests with private user goals.}
\label{fig:prompts-service}
\end{figure*}

\begin{figure*}[!p]
\centering
\includegraphics[width=\textwidth]{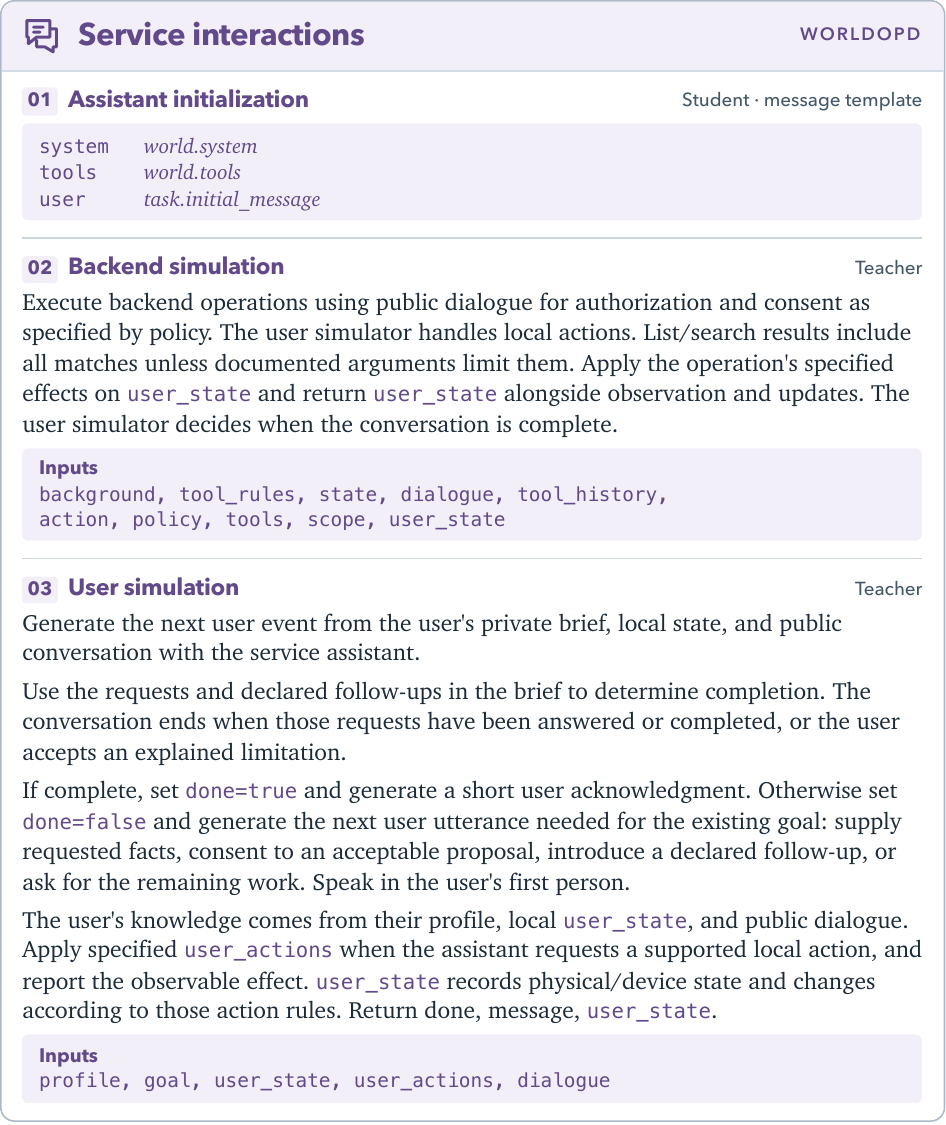}
\caption{\textbf{Service interactions.} The teacher simulates backend operations and user replies from separate inputs. Italics indicate fields populated at runtime.}
\label{fig:prompts-dialogue}
\end{figure*}

\begin{figure*}[!p]
\centering
\includegraphics[width=\textwidth]{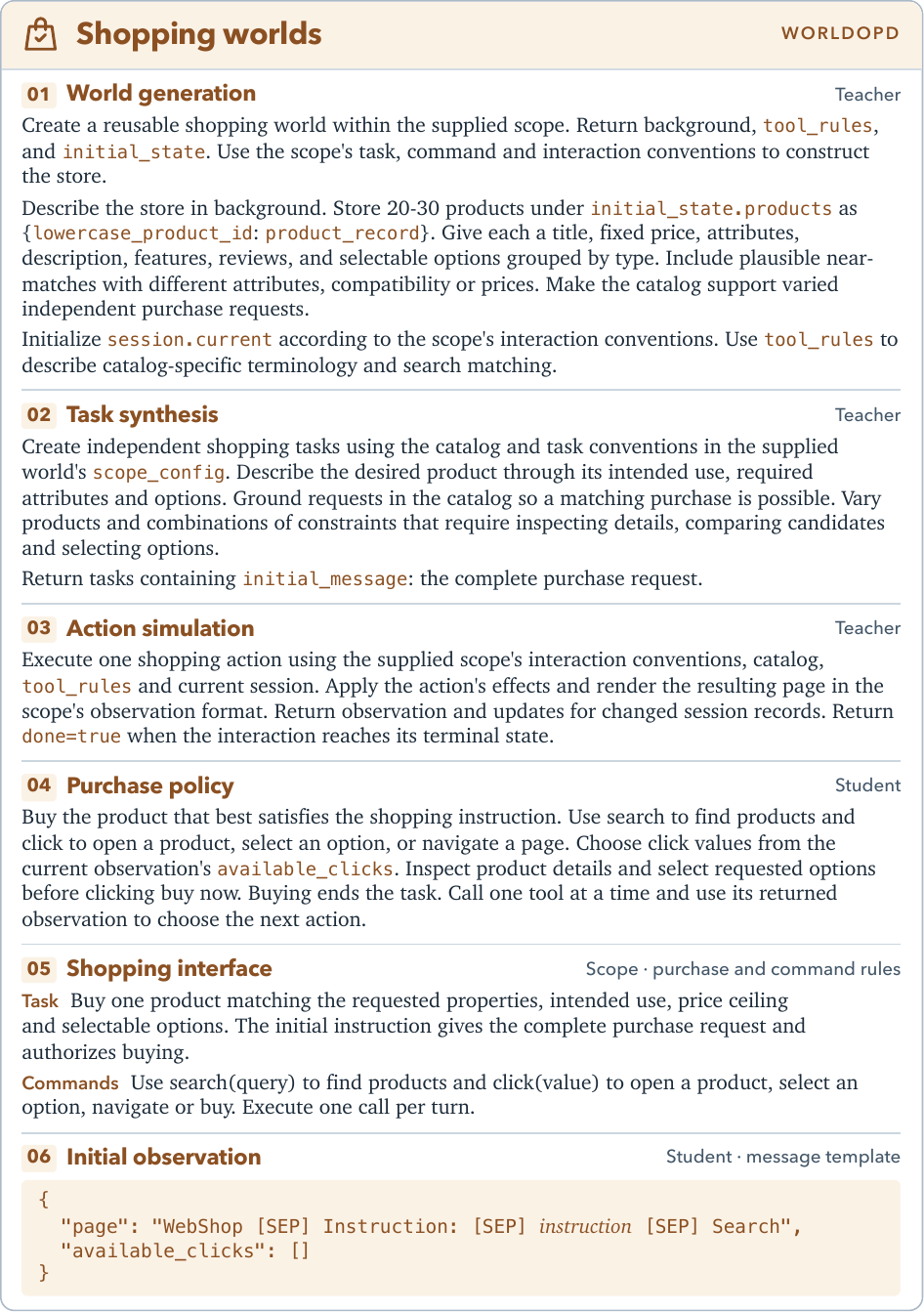}
\caption{\textbf{Shopping worlds.} The teacher generates the catalog and simulates the storefront. The student searches for products and selects options to meet the purchase request.}
\label{fig:prompts-shopping}
\end{figure*}

%% file: custom.bib
@inproceedings{agarwal2024gkd,
  title     = {On-Policy Distillation of Language Models: Learning from Self-Generated Mistakes},
  author    = {Agarwal, Rishabh and Vieillard, Nino and Zhou, Yongchao and Stanczyk, Piotr and Ramos Garea, Sabela and Geist, Matthieu and Bachem, Olivier},
  booktitle = {International Conference on Learning Representations},
  year      = {2024},
  url       = {https://proceedings.iclr.cc/paper_files/paper/2024/hash/5be69a584901a26c521c2b51e40a4c20-Abstract-Conference.html}
}

@article{fu2026oneshot,
  title         = {Rethinking On-Policy Distillation of Large Language Models {II}: One Training Example},
  author        = {Fu, Zixuan and He, Bingxiang and Zuo, Yuxin and Huang, Haohuan and Zhang, Jinqian and Xiao, Ruhang and Qian, Cheng and Luo, Qinyu and Gao, Huan-ang and Wang, Yudong and Liu, Zhiyuan and Ding, Ning and Xiao, Chaojun},
  journal       = {arXiv preprint arXiv:2609.04172},
  year          = {2026},
  eprint        = {2609.04172},
  archivePrefix = {arXiv},
  primaryClass  = {cs.AI},
  doi           = {10.48550/arXiv.2609.04172},
  url           = {https://arxiv.org/abs/2609.04172}
}

@article{li2026datafree,
  title         = {Data-free On-policy Distillation},
  author        = {Li, Gengsheng and Zheng, Mao and Song, Mingyang and Sun, Jie and Liu, Zeyuan and Liu, Ruiqi and Zhong, Qiyong and Guo, Haiyun and Fang, Junfeng and Wang, Jinqiao},
  journal       = {arXiv preprint arXiv:2609.14193},
  year          = {2026},
  eprint        = {2609.14193},
  archivePrefix = {arXiv},
  primaryClass  = {cs.LG},
  doi           = {10.48550/arXiv.2609.14193},
  url           = {https://arxiv.org/abs/2609.14193}
}

@article{wang2026madopd,
  title         = {{MAD-OPD}: Breaking the Ceiling in On-Policy Distillation via Multi-Agent Debate},
  author        = {Wang, Jianze and Liu, Ying and Chen, Jinlong and Hu, Xuchun and Zhang, Qilong and Cao, Yu and Wang, Jun and Yang, Hua and Xie, Yong and Chen, Qianglong},
  journal       = {arXiv preprint arXiv:2605.01347},
  year          = {2026},
  eprint        = {2605.01347},
  archivePrefix = {arXiv},
  primaryClass  = {cs.CL},
  doi           = {10.48550/arXiv.2605.01347},
  url           = {https://arxiv.org/abs/2605.01347}
}

@article{wang2026tcod,
  title         = {{TCOD}: Exploring Temporal Curriculum in On-Policy Distillation for Multi-turn Autonomous Agents},
  author        = {Wang, Jiaqi and Zhang, Wenhao and Shi, Weijie and Li, Yaliang and Cheng, James},
  journal       = {arXiv preprint arXiv:2604.24005},
  year          = {2026},
  eprint        = {2604.24005},
  archivePrefix = {arXiv},
  primaryClass  = {cs.LG},
  doi           = {10.48550/arXiv.2604.24005},
  url           = {https://arxiv.org/abs/2604.24005}
}

@article{li2026guided,
  title         = {On-Policy Distillation with Curriculum Turn-level Guidance for Multi-turn Agents},
  author        = {Li, Gengsheng and Zheng, Mao and Song, Mingyang and Liu, Ruiqi and Yang, Tianyu and Sun, Jie and Zhong, Qiyong and Guo, Haiyun and Fang, Junfeng and Zhang, Dan and Wang, Jinqiao},
  journal       = {arXiv preprint arXiv:2606.15912},
  year          = {2026},
  eprint        = {2606.15912},
  archivePrefix = {arXiv},
  primaryClass  = {cs.LG},
  doi           = {10.48550/arXiv.2606.15912},
  url           = {https://arxiv.org/abs/2606.15912}
}

@article{chen2026futurebridge,
  title         = {Look Ahead Before You Distill: Future Trajectory Validation of Teacher Guidance for Agentic On-Policy Distillation},
  author        = {Chen, Chishui and Fan, Yaoyou and Sun, Te and Yang, Yi and Sun, Chenghao and Mao, Delin and Qiao, Hongbo and Zhang, Zuowei and Wang, Junxi and Sun, Chenxing and Hu, Yangen and Pan, Lu and Liu, Xuyang and Zhang, Linfeng},
  journal       = {arXiv preprint arXiv:2608.01953},
  year          = {2026},
  eprint        = {2608.01953},
  archivePrefix = {arXiv},
  primaryClass  = {cs.CL},
  doi           = {10.48550/arXiv.2608.01953},
  url           = {https://arxiv.org/abs/2608.01953}
}

@article{gui2026stride,
  title         = {Know When to Stop, Where to Restart: Accelerating Multi-Turn Agentic On-Policy Distillation},
  author        = {Gui, Zhiyu and Huang, Kexin and Guo, Jia and Wu, Junkang and Wang, Zihao and Zhang, Zhiqiang and Zhou, Jun and Wu, Jiancan and Wang, Xiang},
  journal       = {arXiv preprint arXiv:2609.14636},
  year          = {2026},
  eprint        = {2609.14636},
  archivePrefix = {arXiv},
  primaryClass  = {cs.LG},
  doi           = {10.48550/arXiv.2609.14636},
  url           = {https://arxiv.org/abs/2609.14636}
}

@article{wang2026skillsd,
  title = {{Skill-SD: Skill-Conditioned Self-Distillation for Multi-turn LLM Agents}},
  author = {Hao Wang and Guozhi Wang and Han Xiao and Yufeng Zhou and Yue Pan and Jichao Wang and Ke Xu and Yafei Wen and Xiaohu Ruan and Xiaoxin Chen and Honggang Qi},
  journal = {arXiv preprint arXiv:2604.10674},
  year = {2026},
  eprint = {2604.10674},
  archivePrefix = {arXiv},
  primaryClass = {cs.LG},
  doi = {10.48550/arXiv.2604.10674},
  url = {https://arxiv.org/abs/2604.10674}
}

@article{yeo2026hintsd,
  title = {{HINT-SD: Targeted Hindsight Self-Distillation for Long-Horizon Agents}},
  author = {Woongyeong Yeo and Yumin Choi and Taekyung Ki and Sung Ju Hwang},
  journal = {arXiv preprint arXiv:2605.17873},
  year = {2026},
  eprint = {2605.17873},
  archivePrefix = {arXiv},
  primaryClass = {cs.LG},
  doi = {10.48550/arXiv.2605.17873},
  url = {https://arxiv.org/abs/2605.17873}
}

@article{zhang2026lopd,
  title = {{Latent On-Policy Self-Distillation}},
  author = {Guibin Zhang and Jiayang Lyu and Ran Sun and Xinlei Yu and Haoyu Zhao and Qibing Ren and Shuicheng Yan},
  journal = {arXiv preprint arXiv:2608.13040},
  year = {2026},
  eprint = {2608.13040},
  archivePrefix = {arXiv},
  primaryClass = {cs.LG},
  doi = {10.48550/arXiv.2608.13040},
  url = {https://arxiv.org/abs/2608.13040}
}

@article{barres2025tau2,
  title   = {{$\tau^2$-Bench}: Evaluating Conversational Agents in a Dual-Control Environment},
  author  = {Barres, Victor and Dong, Honghua and Ray, Soham and Si, Xujie and Narasimhan, Karthik},
  journal = {arXiv preprint arXiv:2506.07982},
  year    = {2025},
  url     = {https://arxiv.org/abs/2506.07982}
}

@inproceedings{shridhar2021alfworld,
  title     = {{ALFWorld}: Aligning Text and Embodied Environments for Interactive Learning},
  author    = {Shridhar, Mohit and Yuan, Xingdi and C{\^o}t{\'e}, Marc-Alexandre and Bisk, Yonatan and Trischler, Adam and Hausknecht, Matthew},
  booktitle = {International Conference on Learning Representations},
  year      = {2021},
  url       = {https://arxiv.org/abs/2010.03768}
}

@inproceedings{yao2022webshop,
  title     = {{WebShop}: Towards Scalable Real-World Web Interaction with Grounded Language Agents},
  author    = {Yao, Shunyu and Chen, Howard and Yang, John and Narasimhan, Karthik},
  booktitle = {Advances in Neural Information Processing Systems},
  volume    = {35},
  year      = {2022},
  url       = {https://arxiv.org/abs/2207.01206}
}

@article{zhou2026turnopd,
  title   = {{TurnOPD}: Making On-Policy Distillation Turn-Aware for Efficient Long-Horizon Agent Training},
  author  = {Zhou, Yuhang and Zheng, Kai and Li, Haoling and Peng, Dengyun and Xu, Can and Chen, Jingjing},
  journal = {arXiv preprint arXiv:2607.05804},
  year    = {2026},
  url     = {https://arxiv.org/abs/2607.05804}
}

@article{shen2026toolcalldrift,
  title   = {When Top-$K$ Misses the Decision: Tool-Call Drift in Multi-Teacher On-Policy Distillation},
  author  = {Shen, Jiabin and Chen, Guang and Mao, Chengjun},
  journal = {arXiv preprint arXiv:2607.07050},
  year    = {2026},
  url     = {https://arxiv.org/abs/2607.07050}
}

@article{sun2026ask2distill,
  title   = {Ask to Distill: Learning to Synthesize Data for On-Policy Distillation},
  author  = {Sun, Jiashuo and Zhang, Hao and Xu, Xueqiang and Wang, Heng and Xie, Yixuan and Jiang, Pengcheng and Yue, Zhenrui and Fan, Jiajun and Li, Peiran and Liu, Ge and Wang, Shaowen and Han, Jiawei},
  journal = {arXiv preprint arXiv:2610.27450},
  year    = {2026},
  url     = {https://arxiv.org/abs/2610.27450}
}

@inproceedings{xi2025agentgym,
  title     = {{AgentGym}: Evaluating and Training Large Language Model-based Agents across Diverse Environments},
  author    = {Xi, Zhiheng and Ding, Yiwen and Chen, Wenxiang and Hong, Boyang and Guo, Honglin and Wang, Junzhe and Guo, Xin and Yang, Dingwen and Liao, Chenyang and He, Wei and Gao, Songyang and Chen, Lu and Zheng, Rui and Zou, Yicheng and Gui, Tao and Zhang, Qi and Qiu, Xipeng and Huang, Xuanjing and Wu, Zuxuan and Jiang, Yu-Gang},
  booktitle = {Proceedings of the 63rd Annual Meeting of the Association for Computational Linguistics (Volume 1: Long Papers)},
  pages     = {27914--27961},
  year      = {2025},
  url       = {https://aclanthology.org/2025.acl-long.1355/}
}

@article{liao2026reopd,
  title   = {Multi-Turn On-Policy Distillation with Prefix Replay},
  author  = {Liao, Baohao and Dong, Hanze and Monz, Christof and Xu, Xinxing and Dong, Li and Wei, Furu},
  journal = {arXiv preprint arXiv:2607.04763},
  year    = {2026},
  url     = {https://arxiv.org/abs/2607.04763}
}

@article{sheng2024hybridflow,
  title   = {{HybridFlow}: A Flexible and Efficient {RLHF} Framework},
  author  = {Sheng, Guangming and Zhang, Chi and Ye, Zilingfeng and Wu, Xibin and Zhang, Wang and Zhang, Ru and Peng, Yanghua and Lin, Haibin and Wu, Chuan},
  journal = {arXiv preprint arXiv:2409.19256},
  year    = {2024},
  url     = {https://arxiv.org/abs/2409.19256}
}

@inproceedings{kwon2023efficient,
  title     = {Efficient Memory Management for Large Language Model Serving with {PagedAttention}},
  author    = {Kwon, Woosuk and Li, Zhuohan and Zhuang, Siyuan and Sheng, Ying and Zheng, Lianmin and Yu, Cody Hao and Gonzalez, Joseph E. and Zhang, Hao and Stoica, Ion},
  booktitle = {Proceedings of the ACM SIGOPS 29th Symposium on Operating Systems Principles},
  year      = {2023},
  url       = {https://arxiv.org/abs/2309.06180}
}

@article{cote2018textworld,
  title   = {{TextWorld}: A Learning Environment for Text-based Games},
  author  = {C{\^o}t{\'e}, Marc-Alexandre and K{\'a}d{\'a}r, {\'A}kos and Yuan, Xingdi and Kybartas, Ben and Barnes, Tavian and Fine, Emery and Moore, James and Tao, Ruo Yu and Hausknecht, Matthew and El Asri, Layla and Adada, Mahmoud and Tay, Wendy and Trischler, Adam},
  journal = {arXiv preprint arXiv:1806.11532},
  year    = {2018},
  url     = {https://arxiv.org/abs/1806.11532}
}

@inproceedings{wang2022scienceworld,
  title     = {{ScienceWorld}: Is your Agent Smarter than a 5th Grader?},
  author    = {Wang, Ruoyao and Jansen, Peter and C{\^o}t{\'e}, Marc-Alexandre and Ammanabrolu, Prithviraj},
  booktitle = {Proceedings of the 2022 Conference on Empirical Methods in Natural Language Processing},
  pages     = {11279--11298},
  year      = {2022},
  publisher = {Association for Computational Linguistics},
  doi       = {10.18653/v1/2022.emnlp-main.775},
  url       = {https://aclanthology.org/2022.emnlp-main.775/}
}

@inproceedings{fu2025agentrefine,
  title     = {{AgentRefine}: Enhancing Agent Generalization through Refinement Tuning},
  author    = {Fu, Dayuan and He, Keqing and Wang, Yejie and Hong, Wentao and Gongque, Zhuoma and Zeng, Weihao and Wang, Wei and Wang, Jingang and Cai, Xunliang and Xu, Weiran},
  booktitle = {The Thirteenth International Conference on Learning Representations},
  year      = {2025},
  url       = {https://openreview.net/forum?id=FDimWzmcWn}
}

@article{ma2026mopd,
  title   = {{MOPD}: Multi-Teacher On-Policy Distillation for Capability Integration in {LLM} Post-Training},
  author  = {Ma, Wenhan and Wei, Jianyu and Zhao, Liang and Zhang, Hailin and Xiao, Bangjun and Li, Lei and Yang, Qibin and Gao, Bofei and Wang, Yudong and Li, Rang and Dong, Jinhao and Sui, Zhifang and Luo, Fuli},
  journal = {arXiv preprint arXiv:2606.30406},
  year    = {2026},
  url     = {https://arxiv.org/abs/2606.30406}
}

@article{yang2025qwen3,
  title   = {{Qwen3} Technical Report},
  author  = {An Yang and Anfeng Li and Baosong Yang and Beichen Zhang and Binyuan Hui and Bo Zheng and Bowen Yu and Chang Gao and Chengen Huang and Chenxu Lv and Chujie Zheng and Dayiheng Liu and Fan Zhou and Fei Huang and Feng Hu and Hao Ge and Haoran Wei and Huan Lin and Jialong Tang and Jian Yang and Jianhong Tu and Jianwei Zhang and Jianxin Yang and Jiaxi Yang and Jing Zhou and Jingren Zhou and Junyang Lin and Kai Dang and Keqin Bao and Kexin Yang and Le Yu and Lianghao Deng and Mei Li and Mingfeng Xue and Mingze Li and Pei Zhang and Peng Wang and Qin Zhu and Rui Men and Ruize Gao and Shixuan Liu and Shuang Luo and Tianhao Li and Tianyi Tang and Wenbiao Yin and Xingzhang Ren and Xinyu Wang and Xinyu Zhang and Xuancheng Ren and Yang Fan and Yang Su and Yichang Zhang and Yinger Zhang and Yu Wan and Yuqiong Liu and Zekun Wang and Zeyu Cui and Zhenru Zhang and Zhipeng Zhou and Zihan Qiu},
  journal = {arXiv preprint arXiv:2505.09388},
  year    = {2025},
  url     = {https://arxiv.org/abs/2505.09388}
}

@inproceedings{yao2023react,
  title     = {{ReAct}: Synergizing Reasoning and Acting in Language Models},
  author    = {Yao, Shunyu and Zhao, Jeffrey and Yu, Dian and Du, Nan and Shafran, Izhak and Narasimhan, Karthik and Cao, Yuan},
  booktitle = {International Conference on Learning Representations},
  year      = {2023},
  url       = {https://arxiv.org/abs/2210.03629}
}

@inproceedings{liu2024agentbench,
  title     = {{AgentBench}: Evaluating {LLM}s as Agents},
  author    = {Liu, Xiao and Yu, Hao and Zhang, Hanchen and Xu, Yifan and Lei, Xuanyu and Lai, Hanyu and Gu, Yu and Ding, Hangliang and Men, Kaiwen and Yang, Kejuan and Zhang, Shudan and Deng, Xiang and Zeng, Aohan and Du, Zhengxiao and Zhang, Chenhui and Shen, Sheng and Zhang, Tianjun and Su, Yu and Sun, Huan and Huang, Minlie and Dong, Yuxiao and Tang, Jie},
  booktitle = {International Conference on Learning Representations},
  year      = {2024},
  url       = {https://proceedings.iclr.cc/paper_files/paper/2024/hash/e9df36b21ff4ee211a8b71ee8b7e9f57-Abstract-Conference.html}
}

@article{shao2024deepseekmath,
  title   = {{DeepSeekMath}: Pushing the Limits of Mathematical Reasoning in Open Language Models},
  author  = {Shao, Zhihong and Wang, Peiyi and Zhu, Qihao and Xu, Runxin and Song, Junxiao and Bi, Xiao and Zhang, Haowei and Zhang, Mingchuan and Li, Y. K. and Wu, Y. and Guo, Daya},
  journal = {arXiv preprint arXiv:2402.03300},
  year    = {2024},
  url     = {https://arxiv.org/abs/2402.03300}
}

@article{song2026opdsurvey,
  title   = {A Survey of On-Policy Distillation for Large Language Models},
  author  = {Song, Mingyang and Zheng, Mao},
  journal = {arXiv preprint arXiv:2604.00626},
  year    = {2026},
  url     = {https://arxiv.org/abs/2604.00626}
}

@article{huang2025environmentscaling,
  title   = {Environment Scaling for Interactive Agentic Experience Collection: A Survey},
  author  = {Huang, Yuchen and Li, Sijia and Liu, Minghao and Liu, Wei and Huang, Shijue and Fan, Zhiyuan and Chan, Hou Pong and Fung, Yi R.},
  journal = {arXiv preprint arXiv:2511.09586},
  year    = {2025},
  url     = {https://arxiv.org/abs/2511.09586}
}
